\documentclass[letterpaper]{article} 
\usepackage{aaai2027}  
\usepackage[hyphens]{url}  
\usepackage{graphicx} 
\usepackage{natbib}  
\usepackage{caption} 
\usepackage{algorithm}
\usepackage{algorithmic}
\usepackage{multirow}
\usepackage{amsmath, amssymb}

\usepackage{newfloat}
\usepackage{listings}
\DeclareCaptionStyle{ruled}{labelfont=normalfont,labelsep=colon,strut=off} 
\floatstyle{ruled}
\newfloat{listing}{tb}{lst}{}
\floatname{listing}{Listing}

\usepackage{booktabs}

\title{Mat-PMG: Addressing Material Ambiguity in Object-Centric PBR Estimation via Part-aware Multimodal Guidance}
\author{
    Guanlin Shen\textsuperscript{\rm 1},
    Jingwei Huang\textsuperscript{\rm 2},
    Hao Pan\textsuperscript{\rm 1},
    Bin Wang\textsuperscript{\rm 1}
}
\affiliations{
    \textsuperscript{\rm 1}School of Software, Tsinghua University, China\\
     \textsuperscript{\rm 2}Tencent, China
}

\nocopyright
\begin{document}

\maketitle
\begin{abstract}
While Stable Diffusion (SD) based object-centric PBR estimation excels at albedo prediction, it often struggles on Metallic and Roughness (MR) properties. This stems from a domain gap: unlike high-frequency albedo textures, MR properties are typically ``part-wise low-frequency'', remaining mostly spatially uniform across macroscopically physically homogeneous regions. To explicitly model this characteristic and mitigate material ambiguity, we propose Mat-PMG, a framework that injects part-aware multimodal ``common sense'' priors from Large Pre-trained Models (LPMs). To realize this, we introduce two critical modules. First, accurate part-wise prior extraction requires isolating single-material regions to mitigate ``prior pollution''. To achieve this, we introduce BM-SAM, a bottom-up material-aware segmentation strategy. Second, for effective prior injection, we design the PP-Adapter, a computationally efficient module utilizing masked cross-attention to seamlessly bind these part-level physical priors and global contexts into the diffusion backbone. Extensive experiments demonstrate that Mat-PMG favorably reduces physical misidentifications, achieving highly competitive performance in MR estimation. Code is made public at https://github.com/SerCharles/Mat-PMG.
\end{abstract}

\section{Introduction}
\label{sec:intro}

\begin{figure*}[t]
  \centering
   \includegraphics[width=0.95\linewidth]{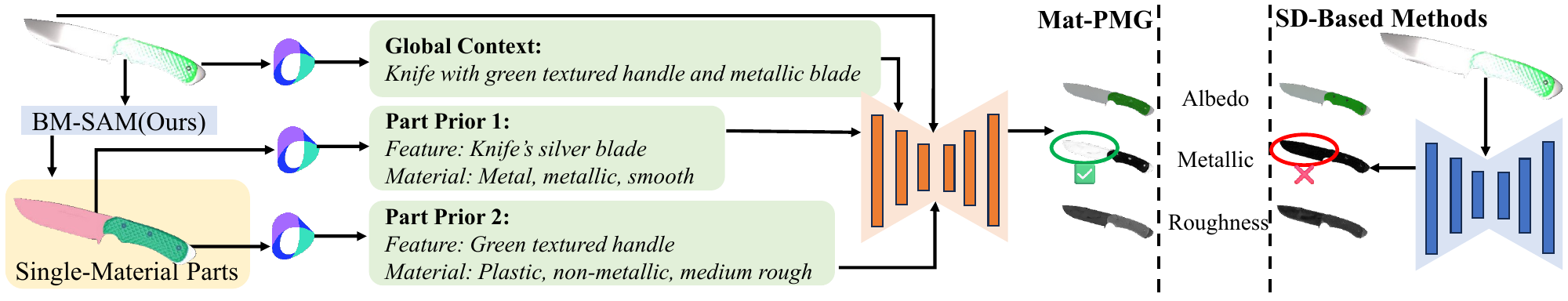}
    \caption{
    \textbf{Addressing material ambiguity via decoupled multimodal priors.} Existing SD-based methods lack physical ``common sense'', causing material hallucinations (e.g., misidentifying a metallic blade). Mat-PMG addresses this by first using BM-SAM to decompose objects into predominantly single-material parts (only representative parts visualized) to mitigate ``prior pollution''. Our efficient PP-Adapter then seamlessly injects the extracted global context and part-wise physical priors into the diffusion backbone (orange U-Net), promoting physically accurate PBR generation.}
   \label{fig:teaser}
\end{figure*}

Acquiring Physically Based Rendering (PBR) materials of an object from a single image is a severely ill-posed inverse rendering task, requiring the disentanglement of intrinsic material properties from geometry and illumination. While optimization-based methods~\cite{Boss_2021_ICCV, NEURIPS2021_58ae749f, 10.1007/978-3-031-72995-9_5, 10.1145/3478513.3480496, Jin_2023_CVPR} achieve high fidelity, they require dense multi-view inputs and expensive per-scene optimization. Recently, conditional generative approaches leveraging Stable Diffusion (SD)~\cite{Rombach_2022_CVPR} have reformulated this into an image-to-image translation task~\cite{Kocsis_2024_CVPR, chen2024intrinsicanything, huang2025dualmat, Zeng_2024, li2025idarb, zhu2025muma, Huang_2025_CVPR, Xiong_2025_CVPR}. By capitalizing on SD's rich generative priors, these methods produce photorealistic albedo maps. However, they frequently fall short in predicting Metallic and Roughness (MR) properties.

This failure stems from a fundamental domain gap. Albedo captures complex, high-frequency visual textures that align well with SD's training. In contrast, MR properties typically exhibit a ``part-wise low-frequency'' characteristic: they commonly exhibit low intra-region variation separated by sparse material boundaries (e.g., a plaid skirt has complex albedo but uniform fabric MR). A SAM-constrained~\cite{kirillov2023segment} oracle piecewise-constant approximation yields metallic/roughness MSEs (0.010/0.005) far below IDARB’s~\cite{li2025idarb} (0.088/0.053), suggesting substantial room for improvement for region-aware material modeling. Because existing diffusion frameworks lack the ``physical common sense'' to perceive these homogeneous parts, they frequently suffer from severe material hallucinations, such as misidentifying a metallic blade as matte plastic.

To mitigate this material ambiguity, Mat-PMG explicitly injects ``common sense'' knowledge from Large Pre-trained Models (LPMs)~\cite{openai2024gpt4technicalreport, liu2024llavanext, guo2025seed15vltechnicalreport, oquab2023dinov2, pmlr-v139-radford21a}. We harness this by decoupling global and part-wise priors. Relying solely on global priors is insufficient due to attention dilution (ignoring fine details, like metallic screws on a plastic handle) and attribute leakage (SD failing to anchor features to exact physical parts). Extracting disambiguated part-wise priors is thus essential, which requires decomposing the object into single-material parts.

However, decomposing single-material parts for an automated pipeline is non-trivial. While concurrent works~\cite{fischer2024sama, 10.1145/3592390} explore material-aware segmentation, they often require specific inputs such as 3D priors or manual point-prompting, making them less suitable for our automated, single-view pipeline. Furthermore, direct application of semantic-driven methods~\cite{li2023semantic, chen2023semantic, peize2023vlpart} groups by object identity, causing under-segmentation (e.g., merging a metallic hub and rubber tire), which yields entangled descriptions and severe "prior pollution." Conversely, appearance-driven methods~\cite{kirillov2023segment} suffer from over-segmentation, as specular highlights shatter continuous materials, inflating downstream computational overhead. To break this dilemma, we introduce BM-SAM (Bottom-up Material-aware SAM). It hierarchically aggregates over-segmented atomic fragments guided by coarse PBR estimations. This strategy effectively mitigates both under- and over-segmentation, yielding robust material-consistent masks that mitigate the pitfalls of semantic biases and lighting artifacts.

Finally, to inject these decoupled priors without disrupting the powerful pre-trained generation capabilities of the SD backbone, we design a computationally efficient, non-invasive Part-aware Prior Adapter (PP-Adapter). Our contributions are summarized as follows:

\begin{itemize}
\item We identify the common ``part-wise low-frequency'' bottleneck in object-centric single-image PBR estimation and propose Mat-PMG, a novel framework that mitigates material ambiguity via multimodal guidance.
\item To mitigate prior pollution, we introduce BM-SAM, a novel bottom-up segmentation pipeline that overcomes under- and over-segmentation dilemmas by using coarse physical guidance for material-aware decomposition.
\item We design a computationally efficient PP-Adapter that seamlessly injects both global contextual and disambiguated part-level priors into the diffusion backbone, achieving highly competitive results while maintaining high computational efficiency.
\end{itemize}

\section{Related Work}
\subsection{Inverse Rendering for PBR Estimation}
PBR estimation is typically tackled via optimization- or learning-based methods. Optimization approaches~\cite{Boss_2021_ICCV, NEURIPS2021_58ae749f, 10.1007/978-3-031-72995-9_5, 10.1145/3478513.3480496, Jin_2023_CVPR}, often combined with NeRFs~\cite{mildenhall2021nerf} or 3D Gaussians~\cite{kerbl20233d}, recover high-fidelity materials but require dense multi-view inputs and per-scene optimization. Conversely, single/sparse-view learning methods have evolved from deterministic networks yielding overly smooth results~\cite{Boss_2020_CVPR, Yi_2023_CVPR, Zhu_2022_CVPR, 10.1145/3630750} to Stable Diffusion (SD)~\cite{Rombach_2022_CVPR} based conditional generation~\cite{Kocsis_2024_CVPR, chen2024intrinsicanything, huang2025dualmat, Zeng_2024}. Recently extended to 3D/multi-view settings~\cite{li2025idarb, zhu2025muma, Huang_2025_CVPR, Xiong_2025_CVPR}, these SD-based methods excel at albedo prediction but often fail on Metallic and Roughness (MR) properties due to a domain gap: SD favors high-frequency textures, whereas MR properties are typically ``part-wise low-frequency''. Our work explicitly bridges this gap using part-aware multimodal priors.

\subsection{Large Pretrained Models and Segmentation Priors}
Large foundation models~\cite{openai2024gpt4technicalreport, liu2024llavanext, oquab2023dinov2, pmlr-v139-radford21a} provide semantic priors for inverse rendering. Methods like PBR3DGen~\cite{wei2025pbr3dgenvlmguidedmeshgeneration} use MLLMs for global text guidance, but this tends to ``average out'' localized materials, causing physical ambiguity. Others (e.g., MaPa~\cite{10.1145/3641519.3657504}, Make-it-real~\cite{fang2024make}) retrieve materials part-by-part from predefined libraries, limiting diversity. Instead, we integrate global semantics with fine-grained part-wise priors.

Crucially, extracting highly-specific part-priors requires robust object decomposition. Although recent methods like SAMa~\cite{fischer2024sama} and Materialistic~\cite{10.1145/3592390} target material segmentation, their reliance on 3D multi-view information or human-in-the-loop interactions limits their direct application in our automated single-image pipeline. Meanwhile, direct application of semantic segmenters~\cite{li2023semantic, chen2023semantic, peize2023vlpart, ren2024grounding, ren2024grounded} causes under-segmentation (merging distinct materials of a single object identity), while class-agnostic models like vanilla SAM~\cite{kirillov2023segment} suffer from over-segmentation due to specular highlights or shadows. To break this dilemma, our BM-SAM aggregates fine-grained geometric fragments guided by coarse physical priors, yielding mainly single-material parts.

\subsection{Feature Injection in Generative Models}
Adapting SD for inverse rendering requires non-invasive feature injection. While PEFT methods like LoRA~\cite{hu2022lora} alter existing weights efficiently, they struggle to dynamically route localized conditions. Adapter architectures (e.g., IP-Adapter~\cite{ye2023ip-adapter}, MV-Adapter~\cite{huang2024mvadapter}) and Spatially-Aware Control (e.g., ControlNet~\cite{zhang2023adding}) are better suited, injecting external features via cross-attention and zero-convolutions without disrupting pre-trained priors. 

Inspired by these mechanisms, we design the PP-Adapter. To inject decoupled priors without feature bleeding across material boundaries, we extend traditional adapters with Masked Cross-Attention, binding localized text features to their physical segments. Combined with zero-convolutions for spatial masks, it explicitly and non-invasively conditions PBR generation on our extracted multi-modal knowledge.

\section{Method}
\subsection{Overview}

\begin{figure}[t]
  \centering
   \includegraphics[width=0.95\linewidth]{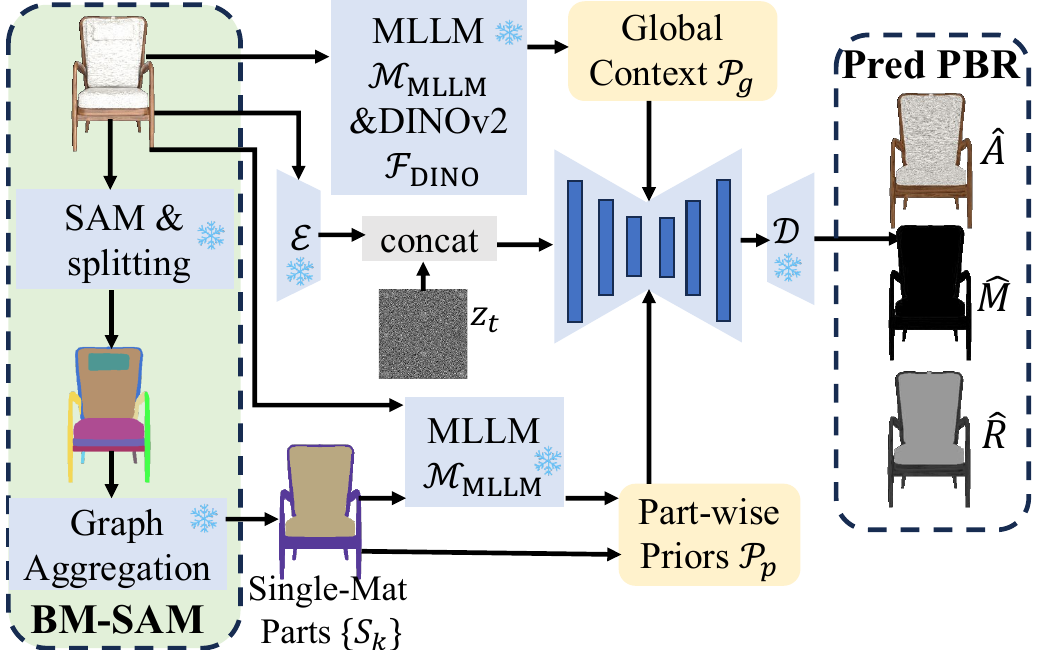}

    \caption{\textbf{Overview of Mat-PMG.} (1) BM-SAM decomposes the input into predominantly single-material parts. (2) Decoupled multi-granularity priors (Global Context $\mathcal{P}_g$ and Part-wise Priors $\mathcal{P}_p$) are extracted from frozen LPMs. (3) These priors explicitly condition the denoising U-Net via the PP-Adapter to address material ambiguity. We jointly optimize the U-Net backbone alongside the adapters.}
   \label{fig:overview}
\end{figure}

\begin{figure*}[t]
  \centering
   \includegraphics[width=0.9\linewidth]{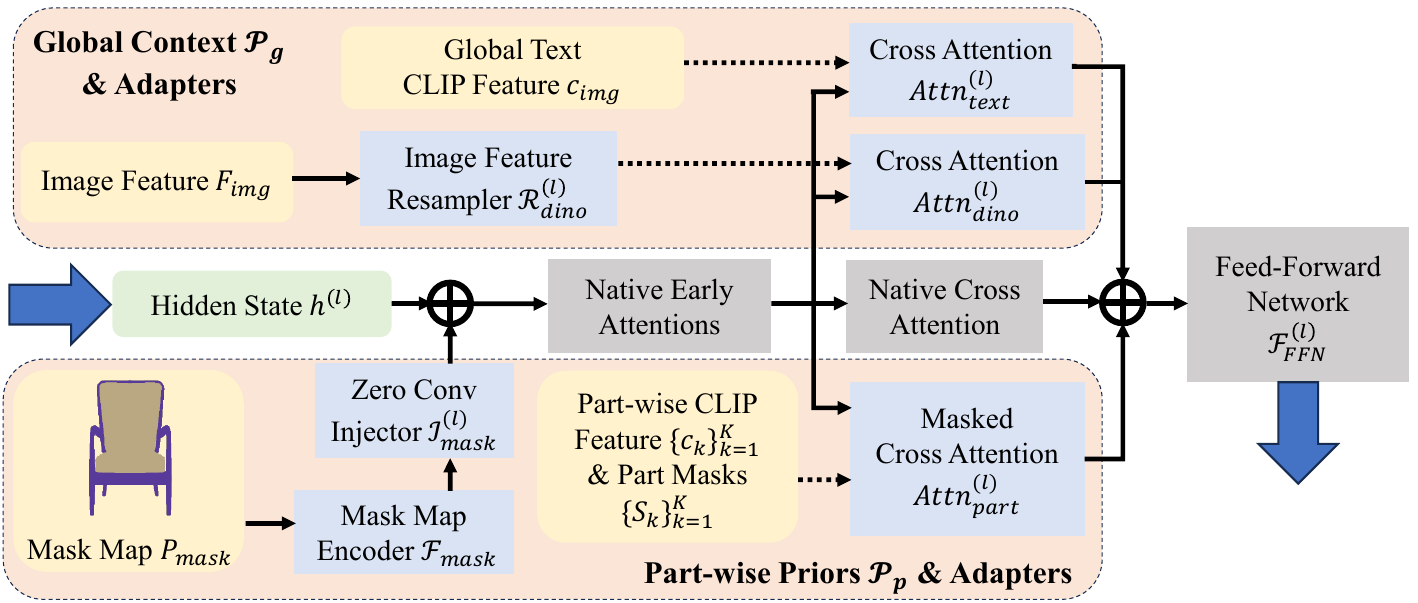}
    \caption{\textbf{Architecture of the PP-Adapter.} Grey/blue/yellow blocks denote the pre-trained backbone, our adapter modules, and pre-computed priors, respectively. Solid/dashed arrows indicate Query (Q) / Key-Value (K, V) inputs. Global priors are injected via standard cross-attention. Crucially, part-wise priors ($\{c_k\}$) utilize Masked Cross-Attention guided by spatial segments ($\{S_k\}$) to mitigate feature bleeding. A shared Mask Map Encoder $\mathcal{F}_{mask}$ provides early boundary conditioning via Zero-Convolutions. Branches are residually added ($\oplus$). Native attentions denote attention blocks from IDARB~\cite{li2025idarb}}
   \label{fig:network}
\end{figure*}

\begin{figure}[t!]
  \centering
   \includegraphics[width=0.88\linewidth]{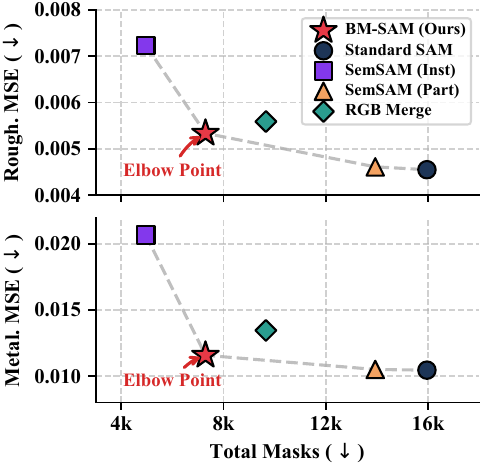}
   \caption{\textbf{Quantitative trade-off between segmentation efficiency (Total Masks) and material reconstruction accuracy (Piecewise MSE).} The dashed line represents the Pareto frontier. SemSAM(inst) and SemSAM(part) denote Semantic-SAM~\cite{li2023semantic} of instance and part level.}
   \label{fig:sam_data}
\end{figure}

We define the PBR material estimation task as a conditional generation problem. Unlike standard image-to-image translation that relies solely on global context, our framework models the probability distribution of PBR maps by explicitly decoupling multimodal guidance into global and part-wise priors to address material ambiguity: 
\begin{equation}
A, M, R \sim p(A, M, R | I, \mathcal{P}_g, \mathcal{P}_p)
\end{equation}
Here, $I \in \mathbb{R}^{H \times W \times 3}$ represents the real-world input RGB image. $A \in \mathbb{R}^{H \times W \times 3}$, $M \in \mathbb{R}^{H \times W \times 1}$, and $R \in \mathbb{R}^{H \times W \times 1}$ are the target albedo, metallic, and roughness maps. $\mathcal{P}_g$ and $\mathcal{P}_p$ denote the extracted global and part-wise prior sets.

As discussed, extracting highly-specific part-wise priors $\mathcal{P}_p$ requires decomposing the object into macroscopically physically homogeneous regions. To achieve this without disrupting the pre-trained diffusion priors, our pipeline consists of three logically sequential stages: (1) extracting single-material parts via BM-SAM, (2) querying decoupled multi-granularity priors, and (3) performing non-invasive injection via PP-Adapter. The overall architecture is shown in Fig.~\ref{fig:overview}.

\subsection{Bottom-Up Material-Aware SAM (BM-SAM)}
\label{sec:bm-sam}
To mitigate the ``prior pollution'' caused by querying Large Pre-trained Models (LPMs) with composite materials, extracted segmentation masks should ideally align with physical material boundaries. As discussed in our introduction, existing semantic- and appearance-based segmentation paradigms struggle with under- or over-segmentation. Therefore, we propose BM-SAM, a bottom-up strategy that robustly aggregates fine-grained atomic fragments based on physical homogeneity, mitigating both semantic biases and illumination artifacts.

\subsubsection{Fragmentation and Splitting}
We first employ SAM~\cite{kirillov2023segment} to generate a dense set of initial geometric fragments $\{ S_{init, k} \}$. To promote mutual exclusivity and minimize spatial overlap, we initialize a label map $\mathbf{L}$ and iteratively assign pixels to masks sorted by area:
\begin{equation}
    \mathbf{L}[p] = k, \quad \forall p \in S_{init, k} \text{ s.t. } \mathbf{L}[p] = 0
\end{equation}
Following morphological cleaning, we split non-contiguous regions to obtain a set of refined, mutually exclusive atomic fragments $\mathcal{S}_{split} = \{S_{split, k}\}$.

\subsubsection{Coarse PBR Guidance for Physical Aggregation}
To guide the aggregation of these fragments based on physical identity rather than RGB gradients (which are corrupted by highlights/shadows), we employ IDARB~\cite{li2025idarb} as an auxiliary network $\Phi_{\text{aux}}$ to predict coarse PBR maps:
\begin{equation}
    \{\tilde{\mathbf{A}}, \tilde{\mathbf{M}}, \tilde{\mathbf{R}} \} = \Phi_{\text{aux}}(I)
\end{equation}
While these coarse predictions lack fine-grained fidelity, they provide an initial disentanglement of intrinsic material properties from illumination, providing a robust signal for evaluating material similarity.

\subsubsection{Graph-based Hierarchical Aggregation}
We formulate the material aggregation as a hierarchical clustering problem on a Region Adjacency Graph (RAG)~\cite{tremeau2000regions} $\mathcal{G}$. Each node $n_i$ represents a fragment, with a physical feature vector $\mathbf{f}_i$ derived from the weighted average of the coarse PBR values:
\begin{equation}
    \mathbf{f}_i = \left[ \lambda_A \mu(\tilde{\mathbf{A}})_i, \lambda_M \mu(\tilde{\mathbf{M}})_i, \lambda_R \mu(\tilde{\mathbf{R}})_i \right]
\end{equation}
where $\mu(\cdot)_i$ denotes the mean value within fragment $i$, and $\lambda$ are hyperparameters balancing the material channels. We define edge weights as the physical dissimilarity $w_{ij} = ||\mathbf{f}_i - \mathbf{f}_j||_2$. We greedily merge the adjacent pair $(n_{i^*}, n_{j^*})$ with the minimum weight if $w_{{i^*}{j^*}} < \tau$ ($\tau$ denotes merging threshold). Node features are dynamically updated via area-weighted averaging. This process yields the final set of predominantly single-material parts $\mathcal{S} = \{S_{k}\}_{k=1}^K$.

\subsection{Decoupled Multimodal Prior Extraction}
With the physical boundaries from BM-SAM, we extract the multi-granularity prior sets $\mathcal{P}_g$ and $\mathcal{P}_p$ to provide both object-level semantics and localized physical common sense.

\subsubsection{Global Context ($\mathcal{P}_g$)}
Global priors establish the macroscopic object identity (e.g., recognizing a ``knife''). We utilize an MLLM (Seed 1.6-VL) to generate a global text description $T_{img}$, encoded by CLIP~\cite{pmlr-v139-radford21a} into $c_{img}$. To capture robust structural semantics that texts might omit, we complement this with dense visual features $F_{img}$ extracted via DINOv2~\cite{oquab2023dinov2}:
\begin{equation}
    c_{img}=\mathcal{T}_{CLIP}(\mathcal{M}_{MLLM}(I)); \quad F_{img}=\mathcal{F}_{DINO}(I)
\end{equation}

\subsubsection{Part-wise Physical Priors ($\mathcal{P}_p$)}
For localized physical attributes, we prompt the MLLM with the cropped regions of $\{ S_{k} \}$. By leveraging the material-consistent regions provided by BM-SAM, the MLLM generates highly specific, material-focused descriptions $\{T_k\}$(e.g., specifically describing the blade as ``metallic''), encoded into CLIP embeddings $\{c_{k} \}$:
\begin{equation}
    \{c_{k} \} = \mathcal{T}_{CLIP}(\mathcal{M}_{MLLM}(I, \{ S_{k} \}))
\end{equation}
Additionally, we construct a colorized mask map $P_{mask} \in \mathbb{R}^{H \times W \times 3}$, assigning a unique color to each part $S_k$. This map serves as an explicit structural anchor, mitigating feature bleeding across parts during the diffusion process.

\subsection{Part-aware Prior Adapter (PP-Adapter)}
To inject these decoupled priors without disrupting the powerful pre-trained generation capabilities of the SD backbone, we design the computationally efficient PP-Adapter~\cite{ye2023ip-adapter, huang2024mvadapter}. The injection operates via two hierarchical streams to handle global and part-wise features separately. Our modified Transformer block is shown in Fig.~\ref{fig:network}.

\subsubsection{Global Semantic Injection}
We inject the global text embedding $c_{img}$ via the standard cross-attention layer $Attn_{text}^{(l)}$. To integrate the dense DINOv2 features $F_{img}$ without incurring massive computational overhead, we employ a Cross-Attention Resampler~\cite{alayrac2022flamingo} $\mathcal{R}_{dino}^{(l)}$ to distill $F_{img}$ into learnable queries $L_{dino}^{(l)}$:
\begin{equation}
    \mathcal{R}_{dino}^{(l)}(F_{img}) = \text{Attn}(L_{dino}^{(l)}, F_{img}, F_{img})
\end{equation}
These compressed visual tokens are injected via a subsequent cross-attention layer $Attn_{dino}^{(l)}$, providing robust object-level structural cues.

\subsubsection{Part-aware Physical Injection}
Downsampled cross-attention inherently struggles to preserve high-frequency boundaries. To address this, we propose a spatio-semantic decoupled pipeline. First, we establish a dense structural scaffold (Spatial) by injecting the mask map $P_{mask}$ via an encoder $\mathcal{F}_{mask}$~\cite{lin2017feature} and a Zero-Convolution layer $\mathcal{I}^{(l)}_{mask}$, yielding boundary-aware latents $\hat{H}^{(l)}$:
\begin{equation}
    \hat{H}^{(l)} = H^{(l)} + \mathcal{I}^{(l)}_{mask}(\mathcal{F}_{mask}(P_{mask}))
\end{equation}
Next, to inject part-wise semantics, a Masked Cross-Attention module constrains spatial interactions with part embeddings $\{c_k\}$ using soft segments $\{S_{k}\}$ ($c_k \in \mathbb{R}^{L \times d}$ denotes the token-level CLIP sequence for the $k$-th part):
\begin{equation}
    Attn_{part}^{(l)}(\hat{H}^{(l)}, \{c_k\}, \{S_{k}\}) = \sum_{k=1}^{K} S_{k} \odot \text{Attn}( \hat{H}^{(l)}, c_k, c_k)
\end{equation}
This sequential design is crucial: early $P_{mask}$ injection relieves the attention module from boundary localization, allowing it to focus primarily on mitigating material ambiguity of each part. Zero-initialization ensures a stable warm-up.

\subsubsection{Progressive Training Strategy}
We fine-tune our network via a two-stage progressive curriculum built upon a zero-initialization scheme. To preserve the pre-trained diffusion priors, our newly introduced attention modules ($Attn_{text}^{(l)}$, $Attn_{dino}^{(l)}$, $Attn_{part}^{(l)}$) inherit weights from the original SD cross-attention layers, while their final output projections and the mask injector $\mathcal{I}^{(l)}_{mask}$ are strictly zero-initialized. Following standard practices~\cite{ye2023ip-adapter, huang2024mvadapter}, this ensures a ``graceful'' start. Building on this stable foundation, we first optimize the network using only global priors ($\mathcal{P}_g$) to establish robust macroscopic semantics. Subsequently, the second stage introduces part-wise priors ($\mathcal{P}_p$) for fine-grained material modulation. This progressive strategy prevents the network from being overwhelmed by localized details before acquiring an overall structural understanding, effectively mirroring our decoupled logic.

\begin{figure}[htbp!]
  \centering
   \includegraphics[width=0.95\linewidth]{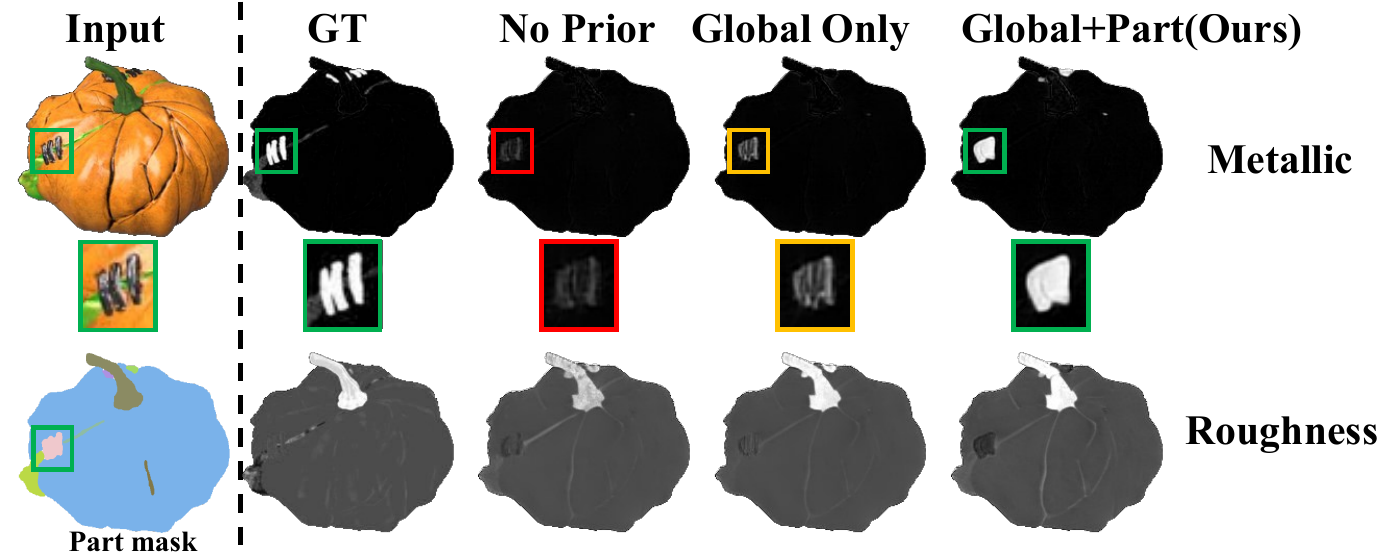}
    \caption{\textbf{Qualitative ablation study.} Without prior guidance, the IDARB~\cite{li2025idarb} baseline (“No Prior”) misses the metal screw on the pumpkin. The introduction of global features (“Global Only”) roughly locates the metallic material but yields blurry estimations. By leveraging part-wise priors (“Ours”), our method successfully recovers this fine-grained metallic detail.}
   \label{fig:ablation_main}
\end{figure}

\section{Experiments}

\begin{figure*}[t!]
  \centering
   \includegraphics[width=0.87\linewidth]{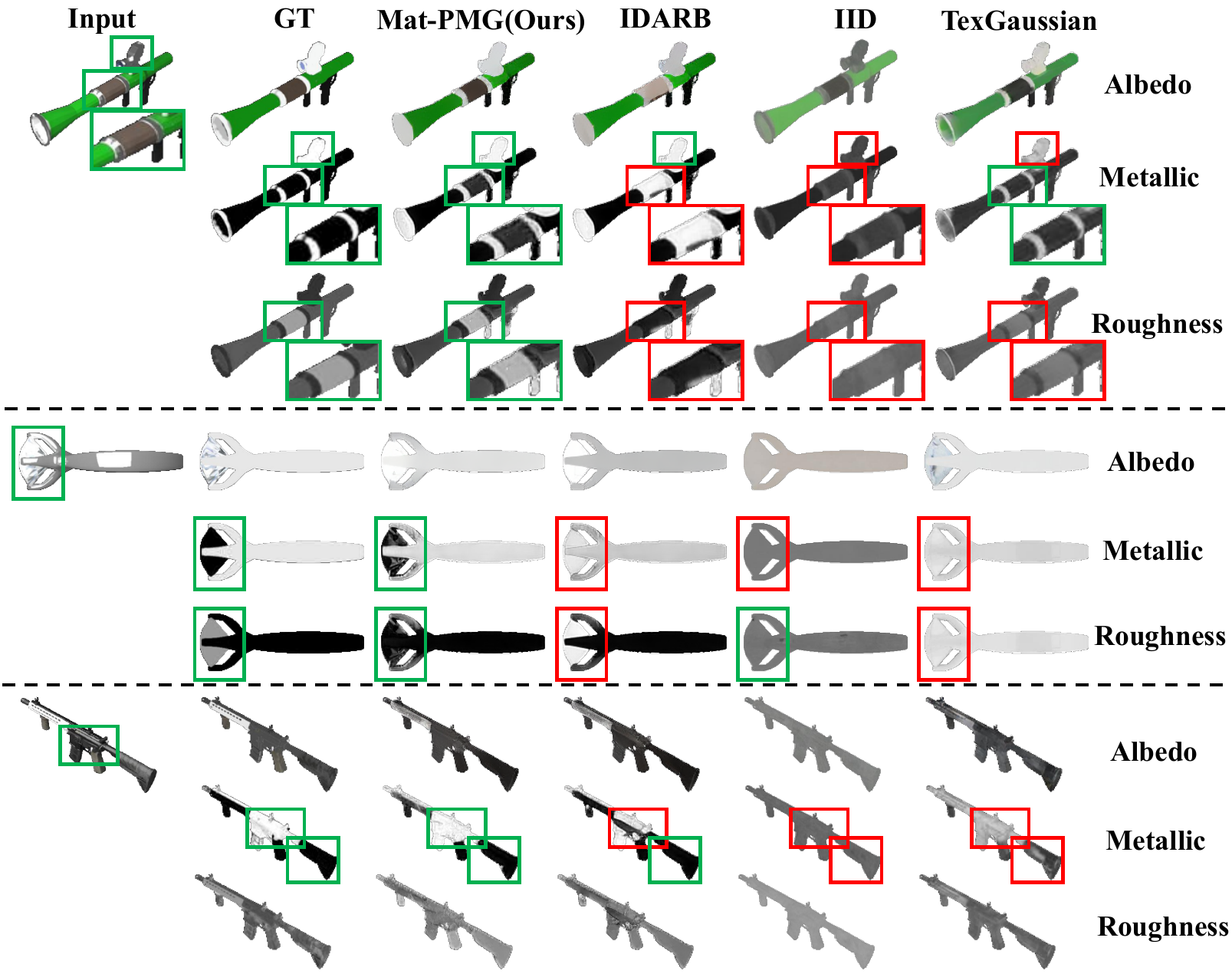}
    \caption{\textbf{Qualitative results on Objaverse~\cite{Deitke_2023_CVPR}.} Zoomed crops (green: GT/success, red: failures) demonstrate that our global and part-aware priors significantly improve MR prediction. We successfully capture metallic micro-parts (rifle, rocket launcher) and mitigate severe categorical errors (diamond).}
   \label{fig:objaverse_main}
\end{figure*}

\begin{figure*}[t!]
  \centering
   \includegraphics[width=0.85\linewidth]{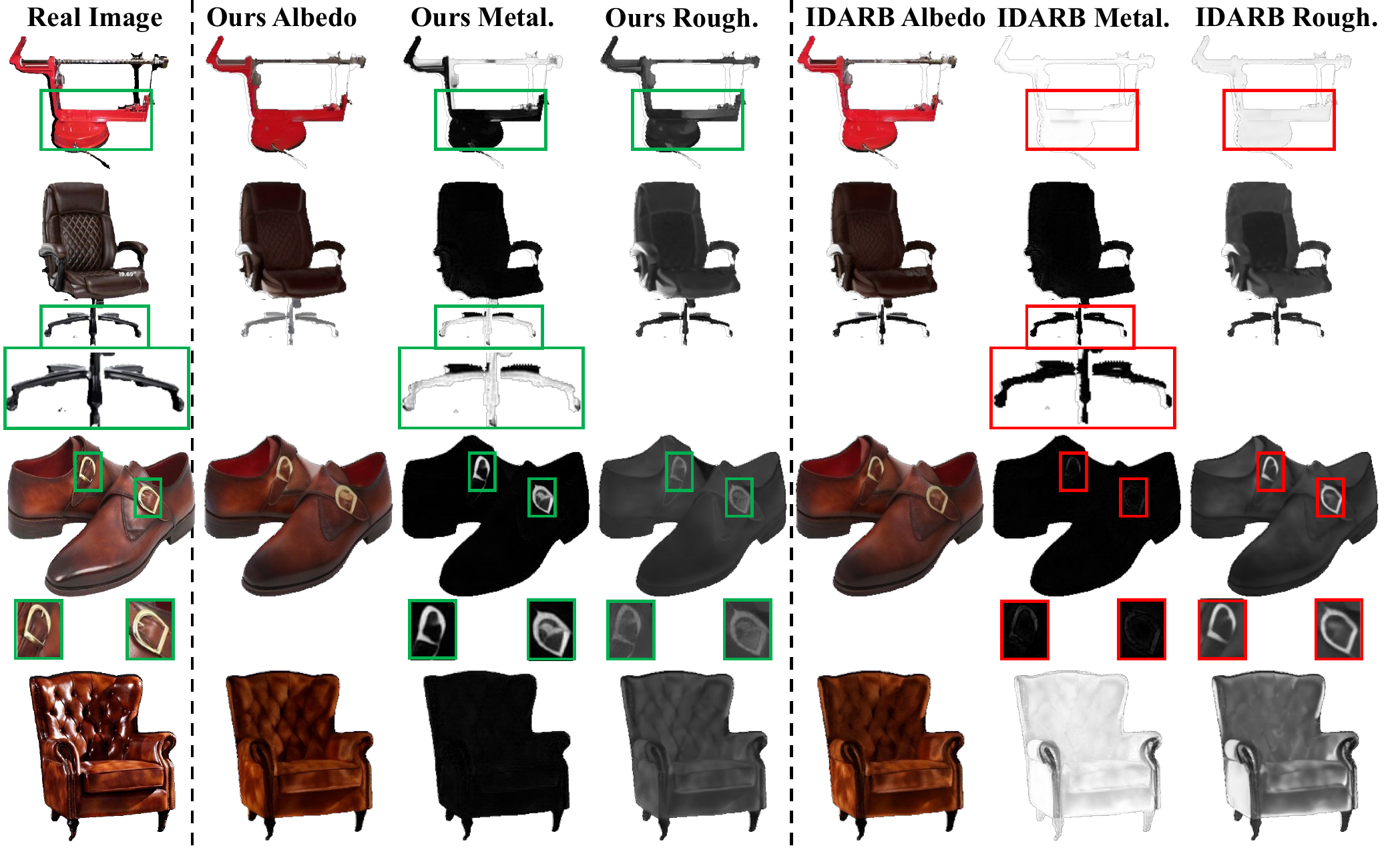}
   \caption{\textbf{Qualitative comparison on real-world images.} Zoomed crops highlight our enhanced MR disentanglement. Our method successfully captures missing metallic micro-parts (chair base, shoe buckles) and mitigates severe categorical errors under complex lighting, correctly handling glossy paint (Row 1) and avoiding highlight baking on leather (Row 4).}
   \label{fig:real_main}
\end{figure*}

\begin{table}[t]

\centering
\begin{tabular}{lcc} 
\toprule
Method &Rough. MSE$\downarrow$ &Metal. MSE$\downarrow$\\
\midrule
\multicolumn{3}{l}{\textbf{Single-view Core}} \\
    IID &0.077 &0.151 \\
    RGB$\leftrightarrow$X &0.092 &0.199 \\
    TexGaussian$^\dagger$ &0.060 &0.170 \\
    Hunyuan3D 2.1$^\dagger$ & 0.099 & 0.135 \\
    IDARB(single) &0.053 &0.088 \\
    Mat-PMG(single)&\textbf{0.048} &\textbf{0.072} \\
\midrule
\multicolumn{3}{l}{\textbf{Multi-view Extension}} \\
    IDARB(multi) &0.033 &0.050 \\
    Mat-PMG(multi)&\textbf{0.032} &\textbf{0.039} \\
\bottomrule
\end{tabular}
\caption{\textbf{Quantitative results on Objaverse~\cite{Deitke_2023_CVPR}.} In our core single-view setting, we demonstrate highly competitive performance against traditional baselines and recent 3D generative methods. $^\dagger$ denotes 3D generative methods evaluated using their official checkpoints. Our multi-view extension also improves over the multi-view IDARB baseline on both MR metrics.}
\label{tab:objaverse}
\end{table}

\begin{table}

  \centering
  \begin{tabular}{c|cc}
    \toprule
    Method  & Rough. MSE$\downarrow$ & Metal. MSE $\downarrow$\\
    \midrule
    No Prior(IDARB)  & 0.053 & 0.088 \\
    Global Only  & 0.049 & 0.076 \\
    Part Only  & 0.052 & 0.086 \\
    Global+Part(Ours)  & \textbf{0.048} & \textbf{0.072} \\
    \bottomrule
  \end{tabular}
      \caption{\textbf{Ablation study on Objaverse~\cite{Deitke_2023_CVPR}.} We evaluate the individual and combined effects of our decoupled priors on the canonical single view. Combining multi-granularity priors yields the best MR estimation.}
      \label{tab:ablation_main}
\end{table}

\subsection{Experimental Setup}
\label{sec:exp_setup}

We train our model on a 29k-object subset of Objaverse~\cite{Deitke_2023_CVPR}, following the data split from TexGaussian~\cite{Xiong_2025_CVPR}, and test on 132 unseen objects under challenging illuminations (e.g., oversaturation) to evaluate robustness. To evaluate the generalization capability of our method, we perform a qualitative analysis on a collected set of object-centric real-world photographs.

We employ the U-Net from IDARB~\cite{li2025idarb} as our backbone, evaluating its performance in both single (our core focus) and multi-view settings. Our method demonstrates high efficiency: training consumes approximately 10 A800 GPU-days, corresponding to 15.6\% of the reported 64 GPU-days used by IDARB, while the generation-stage inference incurs merely a 20.8\% time overhead for with improved MR accuracy. Note that prior extraction is performed once as offline preprocessing. Detailed complexity analyses are in the Supplementary Material.

We compare our method against three SD-based PBR estimation methods: IID~\cite{Kocsis_2024_CVPR}, RGB$\leftrightarrow$X~\cite{Zeng_2024}, and IDARB~\cite{li2025idarb}. For fairness, IID and IDARB are thoroughly fine-tuned on our data; RGB$\leftrightarrow$X uses pre-trained weights as its training code is closed-source. In addition, we compare our results with two 3D PBR material generation methods: TexGaussian~\cite{Xiong_2025_CVPR} and Hunyuan3D 2.1~\cite{hunyuan3d2025hunyuan3d}.

Following IDARB~\cite{li2025idarb}, we use Peak Signal-to-Noise Ratio (PSNR) and Structural Similarity Index Measure (SSIM)~\cite{1284395} for albedo evaluation. For metallic and roughness maps, we use Mean Squared Error (MSE).

\subsection{Analysis of Material-Aware Segmentation (BM-SAM)}
\label{sec:bm_sam_analysis}

\subsubsection{Experimental Setup} We evaluate BM-SAM on 1,320 rendered views from the Objaverse dataset. We compare against several baselines: Standard SAM~\cite{kirillov2023segment}, Semantic-SAM~\cite{li2023semantic} (Instance and Part levels), and an RGB-based merge strategy (utilizing raw RGB instead of PBR guidance). To quantify the efficiency-accuracy trade-off, we introduce two metrics: (1) Mask Cardinality (K) to evaluate computational efficiency (fewer is better), and (2) Piecewise Material MSE ($\mathcal{E}_{pc}^c$) for channel $c \in \{m, r\}$ (metallic or roughness) to measure material purity and establish the minimum error attainable by a predictor constrained to be constant within each segment. Formal definitions, complete comparisons, and visual analyses are provided in the Supplementary Material.

\subsubsection{Results} As shown in Fig.~\ref{fig:sam_data}, BM-SAM strikes a favorable balance. Compared to the severely over-segmented Standard SAM, our method reduces the mask count by over 54\% ($\sim$15.9k to $\sim$7.2k) while incurring a negligible increase in $\mathcal{E}_{pc}$ (e.g., $+0.001$ in Metallic MSE). In contrast, semantic-driven strategies (Semantic SAM) either suffer from severe under-segmentation (yielding $1.91\times$ higher $\mathcal{E}_{pc}^m$) or inefficient semantic fragmentation. 


\subsection{Experimental Results}
\label{sec:exp_results}

\subsubsection{Evaluation on Synthetic Data (Objaverse)}
Tab.~\ref{tab:objaverse} presents quantitative results on Objaverse. Our method outperforms the evaluated baselines on MR metrics, reducing Metallic and Roughness MSE by 18.18\% and 9.43\% in the single-view setting. Furthermore, integrating our module into the multi-view IDARB~\cite{li2025idarb} backbone yields a 22\% Metallic MSE reduction, demonstrating applicability to the multi-view setting. Note that Mat-PMG maintains highly competitive albedo fidelity (e.g., 31.13 PSNR vs. IDARB's 31.09). Since our core contribution inherently focuses on mitigating MR ambiguity, we primarily report Metallic and Roughness metrics in the main text. Comprehensive evaluations and statistical details (multi-seed inference and per-sample analysis, including CIs/medians/quantiles) are provided in the Supplementary Material.

Qualitatively (Fig.~\ref{fig:objaverse_main}), our learned priors effectively rectify categorical errors and recover fine-grained details. The global prior leverages ``common sense'' to resolve visual ambiguities and suppress false metallic predictions on strong specular highlights (the diamond). Simultaneously, the part-wise prior better localizes and estimates micro-structures, such as the metallic rings on the wooden rocket launcher and the metal screw on the pumpkin, showcasing robustness even at the limit of partition resolution.

\subsubsection{Performance on Real-World Images}
To validate in-the-wild generalization, we compare against the SOTA IDARB~\cite{li2025idarb} on object-centric real-world images (Fig.~\ref{fig:real_main}). Benefiting from our priors, we mitigate material collapse caused by complex illumination. Specifically, we demonstrate enhanced global robustness by successfully predicting the glossy, non-metallic nature of the painted machine base, and effectively avoiding severe ``highlight baking'' on the leather armchair (which IDARB hallucinates as metallic). Furthermore, guided by the part-wise prior, our method captures fine-grained metallic micro-structures (e.g., chair base, shoe buckles) that are largely missing in the baseline. Complete real-world results (including Stanford-ORB~\cite{10.1145/3528223.3530177}) are provided in the Supplementary Material.

\subsection{Ablation Study}
\label{sec:ablation}
We evaluate our modules on the Objaverse dataset using a canonical single-view setup (Tab.~\ref{tab:ablation_main}, Fig.~\ref{fig:ablation_main}). While the global prior rectifies macroscopic categorical errors, it struggles with small, localized material details. Introducing the part-wise prior addresses this issue; it aligns MR estimates with physical boundaries and recovers fine-grained micro-structures often lost to global attention dilution (e.g., the metal screw on the pumpkin). Although these micro-structures occupy a small fraction of total pixels (yielding marginal gains in global quantitative metrics), correctly decoupling them is critical for the physical fidelity and perceptual quality of the final assets. Complete ablation comparisons are provided in the Supplementary Material.

\section{Limitation}
\label{sec:limitation}
Mat-PMG's core assumption of ``part-wise low-frequency'' MR properties struggles with inherently high-frequency, spatially varying materials (e.g., rusted metal). Furthermore, as a pipeline-based approach, it inherits foundation model vulnerabilities: Extreme illumination may mislead the SD backbone and MLLM, and the inherent under-segmentation of vanilla SAM may cause the model to miss small micro-parts, leading to error propagation (see Supplementary).

\section{Conclusion}
\label{sec:conclusion}
We presented Mat-PMG, addressing material ambiguity in single-image object-centric PBR estimation via part-aware, multi-granularity guidance. To extract highly-specific priors, we introduced BM-SAM, highlighting material-aware segmentation as a valuable sub-problem. Since our adapter-based design is fundamentally constrained by PBR data scarcity, future work will focus on constructing large-scale, high-fidelity datasets to drive fully end-to-end PBR generation and advanced material-aware segmentation paradigms.

\bibliography{main}


\clearpage
\appendix

\setcounter{figure}{0}
\setcounter{table}{0}
\setcounter{equation}{0}
\renewcommand{\thefigure}{S\arabic{figure}}
\renewcommand{\thetable}{S\arabic{table}}
\renewcommand{\theequation}{S\arabic{equation}}

\twocolumn[
  \begin{center}
    \Large \textbf{Supplementary Material for Mat-PMG}
    \vspace{1.2em}
  \end{center}
]



\begin{figure*}[t]
  \centering
   \includegraphics[width=1.0\linewidth]{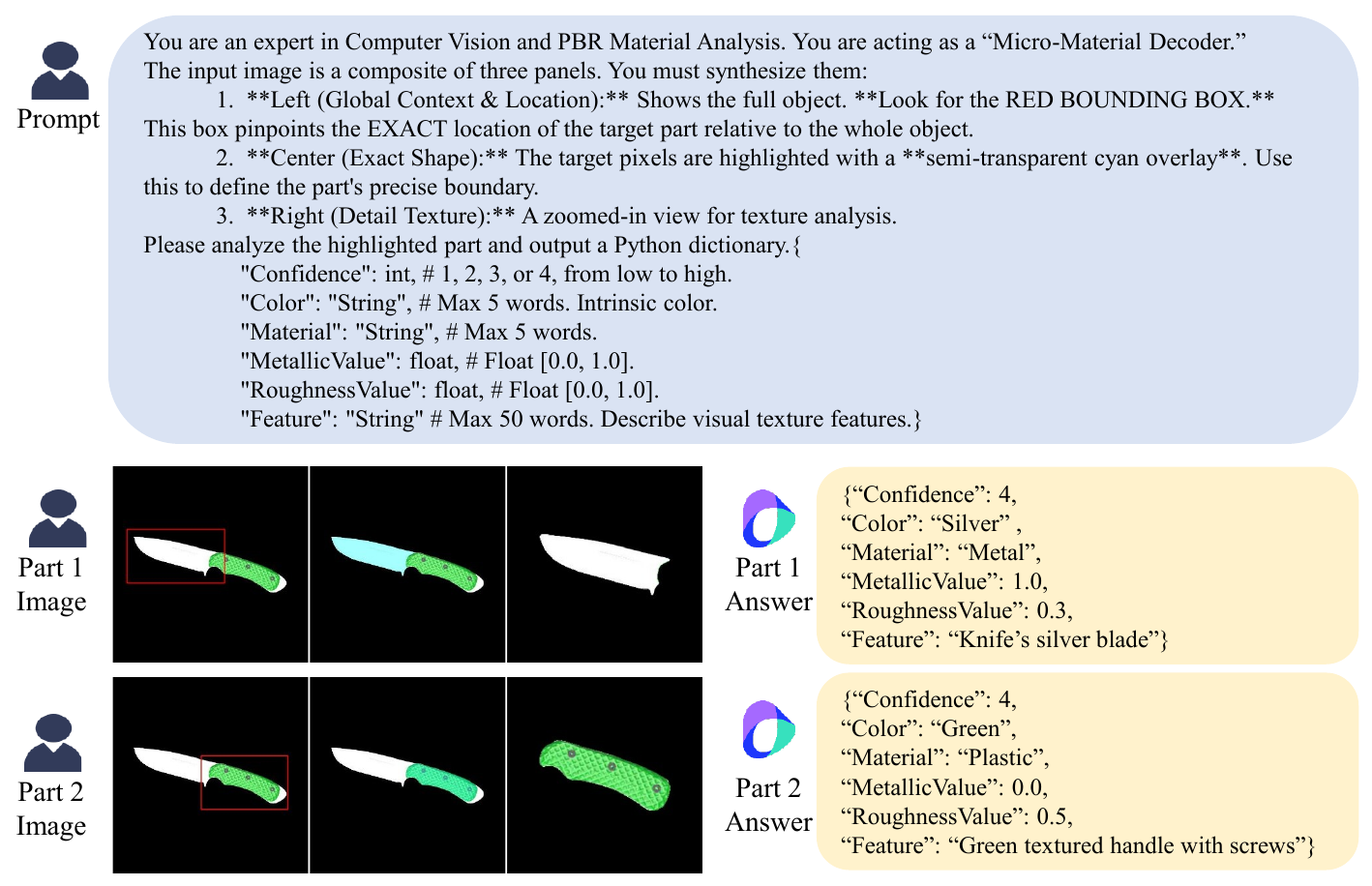}
   \caption{\textbf{Illustration of our MLLM-based generation of Part-wise Text Descriptions.} We concatenate the full image (annotated with a red bounding box and a cyan mask to localize the target part) with the cropped part image as the input. The blue block shows our input prompt, and the yellow blocks display the corresponding Part-wise Text Descriptions generated for two distinct parts of the knife. (for illustrative clarity, only representative primary parts are visualized here)}
   \label{fig:prompt}
\end{figure*}


\section{Preliminary}
\setcounter{equation}{0}

\subsection{Background on Latent Diffusion Models}
Stable Diffusion (SD)~\cite{Rombach_2022_CVPR} is a latent diffusion model built upon the principles of Denoising Diffusion Probabilistic Models (DDPM)~\cite{NEURIPS2020_4c5bcfec}. Instead of operating in the high-dimensional pixel space, SD employs an encoder $\mathcal{E}$ to compress an image $x$ into a lower-dimensional latent representation $z = \mathcal{E}(x)$. The denoising diffusion process is then applied within this latent space. Finally, a decoder $\mathcal{D}$ maps the denoised latent $z_0$ back to the pixel space, $\hat{x} = \mathcal{D}(z_0)$. For conditional generation, given a condition $y$ (e.g., text), the model's U-Net $\epsilon_\theta$ is trained to predict the noise $\epsilon$ added to the noisy latent $z_t$ at timestep $t$. The training objective is formulated as:
\begin{equation}
\mathcal{L} := \mathbb{E}_{\mathbf{x}, y, \epsilon \sim \mathcal{N}(0, 1), t}\left[\|\epsilon - \epsilon_\theta(z_t, t, \tau_\theta(y))\|_2^2\right]
\end{equation}
where $\tau_\theta(y)$ represents the embedding of the condition $y$.

\subsection{Principles of Physically Based Rendering (PBR)}
Physically Based Rendering (PBR) simulates light transport based on physical principles, governed by the Rendering Equation~\cite{kajiya1986rendering}. This equation describes the observed radiance $L_o$ from a point $x$ in the view direction $\omega_o$ as an integral of incident light $L_i$ from direction $\omega_i$ over the hemisphere $\Omega$:
\begin{equation}
L_o(x, \omega_o) = \int_{\Omega} f_r(x, \omega_i, \omega_o) L_i(x, \omega_i) (n \cdot \omega_i) d\omega_i
\end{equation}
where $n$ is the surface normal and $f_r$ is the Bidirectional Reflectance Distribution Function (BRDF)~\cite{nicodemus1965directional}. It describes how light from direction $\omega_i$ is reflected towards $\omega_o$, conserving energy and exhibiting reciprocity ($f_r(x, \omega_i, \omega_o) = f_r(x, \omega_o, \omega_i)$).

The BRDF $f_r$ defines the material's intrinsic properties. We adopt the Disney ``Metallic/Roughness'' workflow~\cite{burley2012physically}, which parameterizes the material using three primary components:
\begin{itemize}
\item \textbf{Albedo} ($A \in \mathbb{R}^{H \times W \times 3}$): The RGB base color of the material.
\item \textbf{Metallic} ($M \in \mathbb{R}^{H \times W \times 1}$): A scalar (0.0 to 1.0) indicating whether the material is dielectric (non-metal) or metallic.
\item \textbf{Roughness} ($R \in \mathbb{R}^{H \times W \times 1}$): A scalar describing the microsurface irregularity, ranging from 0.0 (smooth, mirror-like) to 1.0 (highly diffuse).
\end{itemize}

Given input RGB image(s) $\{I^{v}\}$, our model's objective is to solve the inverse rendering problem by estimating the corresponding intrinsic material maps for each input view, i.e., $\{A^{v}, M^{v}, R^{v}\}$.

\begin{table*}
    \caption{\textbf{Complete quantitative results of different segmentation methods.} Mat. + Merge denotes Materialistic with our merging strategy.}

  \centering
  \begin{tabular}{c|ccccc}
    \toprule
    Segment Methods & Total $K$ of all images$\downarrow$ & $\mathcal{E}_{pc}^m$$\downarrow$ & $\mathcal{E}_{pc}^r$$\downarrow$ & $\sigma_{intra}^m$ $\downarrow$ & $\sigma_{intra}^r$ $\downarrow$\\
    \midrule
    SAM & 15951 & 0.010 & 0.005 & 0.070 & 0.050 \\
    Semantic-SAM(part) & 13931 & 0.011 & 0.005 & 0.070 & 0.050 \\
    Semantic-SAM(instance) & 4957 & 0.021 & 0.007 & 0.088 & 0.059 \\
    RGB Merge & 9654 & 0.013 & 0.006 & 0.076 & 0.054 \\
    Materialistic & 25646 & 0.006 & 0.015 & 0.060 & 0.066 \\
    Mat. + Our Merge & 6553 & 0.007 & 0.016 & 0.045 &0.060 \\ 
    BM-SAM(Ours) & 7292 & 0.011 & 0.005 & 0.076 & 0.055\\ 

    \bottomrule
  \end{tabular}
      \label{tab:sam_all}
\end{table*}

\section{Complete Analysis of Material-Aware Segmentation (BM-SAM)}

\subsection{Experimental Setup and Metrics}
In our BM-SAM experiments, we empirically set the hyperparameters to $\lambda_A = 0.66$(applied uniformly across the three albedo channels), $\lambda_M = \lambda_R = 1.0$, and the merging threshold to $\tau = 0.12$.

To validate the effectiveness of our proposed bottom-up BM-SAM approach, we evaluate its segmentation quality using 1,320 rendered views from 132 objects in the Objaverse test set. We compare our method against several baselines: (1) Standard SAM~\cite{kirillov2023segment} (representing geometry-driven over-segmentation); (2) Semantic-SAM~\cite{li2023semantic} at the part level (representing semantic-driven over-segmentation); (3) Semantic-SAM~\cite{li2023semantic} at the instance level (representing under-segmentation); (4) an RGB-based merge strategy, which follows our bottom-up pipeline but utilizes raw RGB values instead of coarse PBR guidance for aggregation; (5) Materialistic~\cite{10.1145/3592390}, which we forcibly adapt for dense prediction via SAM-like automated grid-prompting to evaluate its viability in an automated pipeline; and (6) Mat-Merge, which applies our PBR-guided hierarchical aggregation strategy directly onto the raw Materialistic outputs. For a fair comparison, the raw mask outputs from the first three baselines are also processed through our fragmentation and splitting pipeline (Section 3.2 in the main paper) to ensure mutually exclusive mask maps.

To comprehensively evaluate the quality of material-aware segmentation, we introduce three complementary metrics:

\subsubsection{Piecewise Material MSE ($\mathcal{E}_{pc}^c$).} This metric assesses the severity of under-segmentation and establishes the theoretical lower bound for our mask-based prediction for a specific material channel $c \in \{m, r\}$ (metallic or roughness). Given a segmentation map $\{S_1, \dots, S_K\}$, we construct a piecewise constant map by assigning each mask region $S_k$ its region-averaged ground truth value $\bar{y}_k^c$. $\mathcal{E}_{pc}^c$ is computed as the standard MSE between this piecewise map and the original ground truth. A higher $\mathcal{E}_{pc}^c$ indicates severe under-segmentation (e.g., blending distinct materials into a single mask). Furthermore, assuming a network achieves perfectly homogeneous prediction per region, $\mathcal{E}_{pc}^c$ represents the minimum error attainable by any predictor constrained to be constant within each segment ($\{S_1, \dots, S_K\}$).

\subsubsection{Mask Cardinality ($K$).} To evaluate over-segmentation and pipeline efficiency, we directly measure the total number of masks, $K = |\{S_1, \dots, S_K\}|$. While producing an excessive number of fragmented masks trivially reduces $\mathcal{E}_{pc}^c$, a large $K$ significantly escalates the computational overhead for downstream preprocessing, training, and inference, and often leads to geometric artifacts. Thus, an optimal segmentation strategy must minimize $K$ while maintaining a low $\mathcal{E}_{pc}^c$.

\subsubsection{Mean Intra-mask Standard Deviation ($\sigma_{intra}^c$).} To explicitly quantify the material purity within the segmented regions, we introduce the mean intra-mask standard deviation for each material channel $c \in \{m, r\}$. For a specific mask $S_k$, let $\sigma_k^c$ denote the standard deviation of the ground truth material values within that region. The overall purity of the segmentation map $\{S_1, \dots, S_K\}$ is evaluated by averaging these standard deviations across all $K$ masks:
\begin{equation}
    \sigma_{intra}^c = \frac{1}{K} \sum_{k=1}^{K} \sigma_k^c
\end{equation}
While $\mathcal{E}_{pc}^c$ measures the global reconstruction error, $\sigma_{intra}^c$ directly measures the local homogeneity. A lower $\sigma_{intra}^c$ indicates that the masks successfully group pixels with highly consistent physical properties, thereby proving that the segmented boundaries successfully align with real material transitions rather than just arbitrary semantic concepts.

\subsection{Quantitative and Qualitative Results}

\subsubsection{Quantitative Results}
As shown in Tab~\ref{tab:sam_all}, BM-SAM achieves a highly favorable balance between segmentation efficiency and material purity. Compared to the severely over-segmented Standard SAM, BM-SAM substantially reduces the mask cardinality $K$ by over 54\%, while suffering only a marginal absolute increase in reconstruction error ($\mathcal{E}_{pc}^m$ increases by merely $0.001$). Conversely, Semantic SAM (Instance) yields the lowest $K$ but suffers from severe under-segmentation, resulting in an $\mathcal{E}_{pc}^m$ and $\mathcal{E}_{pc}^r$ that are $1.91\times$ and $1.4\times$ higher than ours, respectively. Furthermore, compared to the RGB-based merge, our PBR-guided approach reduces $K$ by an additional 24\% while consistently maintaining enhanced piecewise accuracy. Finally, when adapted for automated dense prediction, Materialistic~\cite{10.1145/3592390} suffers from severe over-segmentation (producing $3.5\times$ more masks). Applying our merging strategy (Mat. + Merge) effectively reduces its mask cardinality by 74\% without severely degrading segmentation quality.

\subsubsection{Qualitative Results}
The visual comparisons in Fig.~\ref{fig:sam_all} further explicitly corroborate the advantage of our approach across various scenarios:

First, geometry- and semantic-driven over-segmentation approaches tend to shatter a holistic, single-material part into multiple disjoint fragments due to localized specular highlights or complex local geometry. As observed in the metallic ring of the wine glass and the wooden frame of the chair, identical physical materials are erroneously partitioned into numerous sub-parts. Through our material-based aggregation, BM-SAM effectively merges these macroscopically physically homogeneous fragments, significantly mitigating the over-segmentation issue.

Second, instance-level segmentation methods focus primarily on object-level semantics while largely disregarding physical material compositions. Consequently, they tend to aggressively blend distinct materials into a single mask. For instance, the dielectric body and metallic ring of the rocket launcher, and the metallic head and dielectric handle of the tool are all erroneously merged. Such severe under-segmentation fundamentally violates the single-material requirement essential for our proposed PBR estimation method.

Third, directly relying on raw RGB values for aggregation is highly susceptible to prevalent illumination artifacts. Under the RGB merge strategy, distinct materials sharing similar illumination profiles (e.g., the highlighted dielectric body and the metallic ring of the rocket launcher) are falsely grouped. Conversely, different regions of the exact same metallic ring on the wine glass are left fragmented because their RGB values diverge significantly between the highlighted and shadowed areas. By leveraging robust PBR prior guidance, our BM-SAM effectively addresses these illumination-induced ambiguities.

\begin{figure*}[htbp!]
  \centering
   \includegraphics[width=0.95\linewidth]{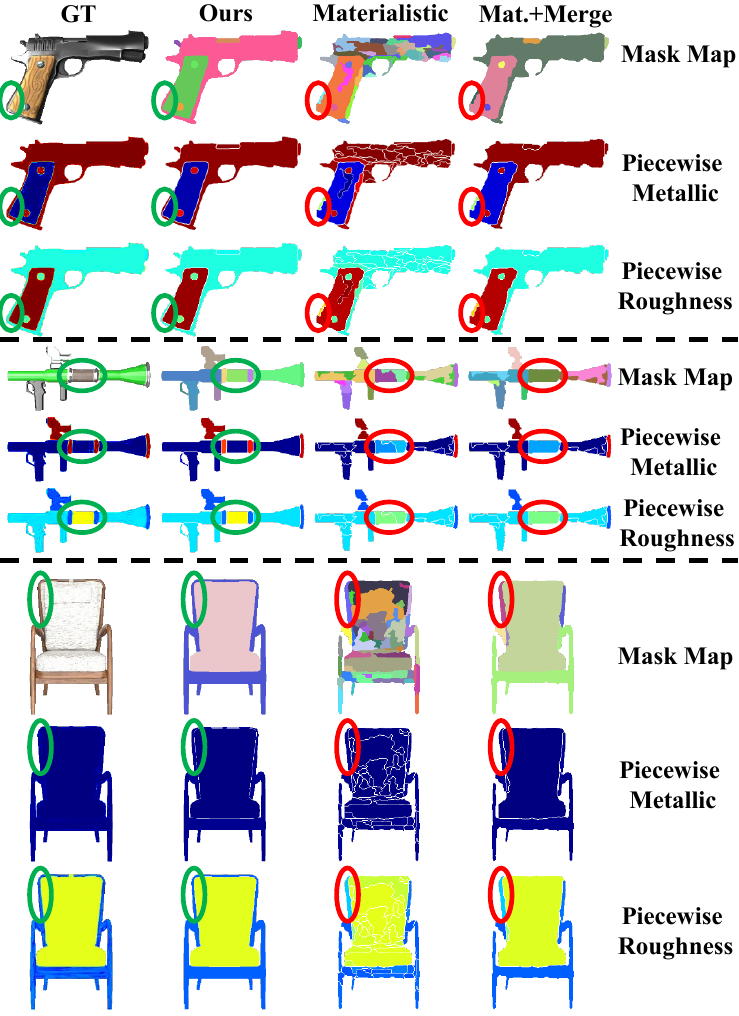}
   \caption{\textbf{Qualitative comparison against Materialistic~\cite{10.1145/3592390}} Top: Mask maps (randomized colors). Bottom: Piecewise constant approximations of material properties (Jet colormap to enhance visual contrast, Blue=0, Red=1) with overlaid mask contours. Mat. + Merge denotes Materialistic with our merging strategy.}
   \label{fig:sam_all_2}
\end{figure*}

Finally, the visual comparison in Fig~\ref{fig:sam_all_2} shows that the adapted Materialistic~\cite{10.1145/3592390} struggles to preserve structural integrity for complex parts (e.g., the chair back and the pistol's wooden grip). Consequently, these initial fragmentation defects hinder the effectiveness of subsequent aggregation; even with our merging strategy applied, it occasionally forces distinct materials into single masks. In contrast, our BM-SAM predominantly handles these challenging material boundaries with high fidelity from the ground up.

\subsection{Analysis and Limitations}

\subsubsection{Summary} In conclusion, BM-SAM effectively strikes a highly favorable balance between segmentation quality and mask cardinality (which directly dictates the computational efficiency of downstream preprocessing, model training, and inference). It serves as a highly reliable and robust material-based segmentation pipeline for inverse rendering. Notably, our BM-SAM incurs merely a ~10\% inference overhead over the standard SAM (excluding the coarse PBR prediction, which operates as an offline preprocessing step).

\subsubsection{Limitations} 
\begin{figure*}[htbp!]
  \centering
   \includegraphics[width=0.9\linewidth]{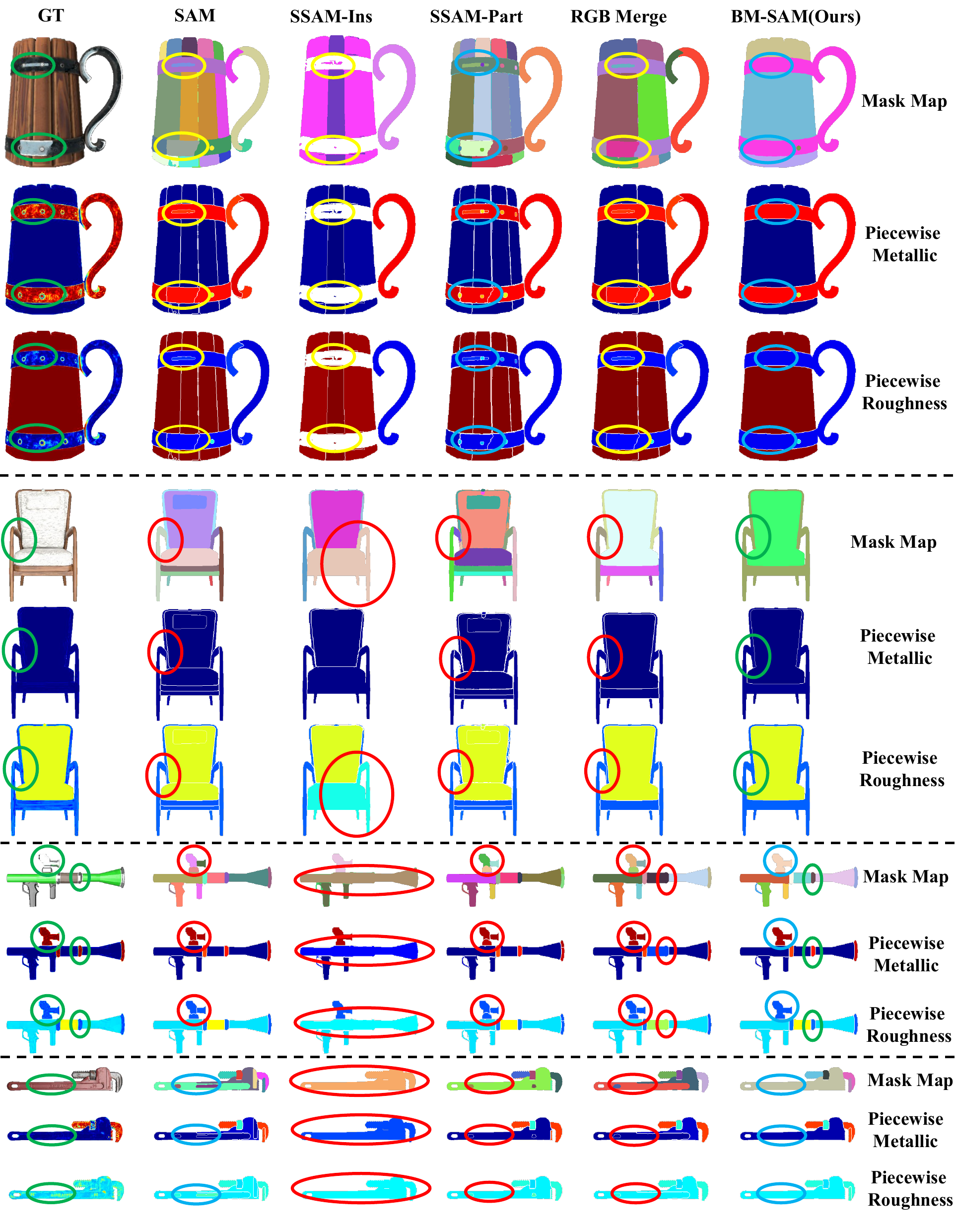}
   \caption{\textbf{Qualitative comparison of segmentation strategies.} Top: Mask maps (randomized colors). Bottom: Piecewise constant approximations of material properties (Jet colormap to enhance visual contrast, Blue=0, Red=1) with overlaid mask contours. SSAM-Ins and SSAM-Part denote Semantic-SAM~\cite{li2023semantic} on the levels of instance and part. Green circles denote results that are correct (or GT), blue circles denote partially correct ones, yellow and red circles denote wrong cases.}
   \label{fig:sam_all}
\end{figure*}

Despite its effectiveness, BM-SAM has inherent limitations. Its segmentation quality heavily relies on the initial over-segmentation capability of the foundational SAM model and the accuracy of the coarse PBR estimator. For example, if the base SAM fails to isolate fine-grained geometric details in its over-segmentation phase (e.g., the tiny screw on the wine glass's metallic ring is almost completely missed by SAM in Fig.~\ref{fig:sam_all}), BM-SAM inherently cannot recover this boundary. Furthermore, if the coarse PBR estimation fails to completely disentangle materials from lighting (e.g., baking strong specular highlights into the predicted albedo or roughness maps), the subsequent material-based aggregation may yield suboptimal results.

\subsubsection{Future Work} Future research should focus on establishing more comprehensive datasets and evaluation metrics strictly dedicated to material-aware segmentation, paving the way for intrinsically designing end-to-end models that directly predict physical boundaries with higher fidelity, without heavily relying on heuristic bottom-up aggregation.

\begin{figure*}[htbp!]
  \centering
   \includegraphics[width=0.88\linewidth]{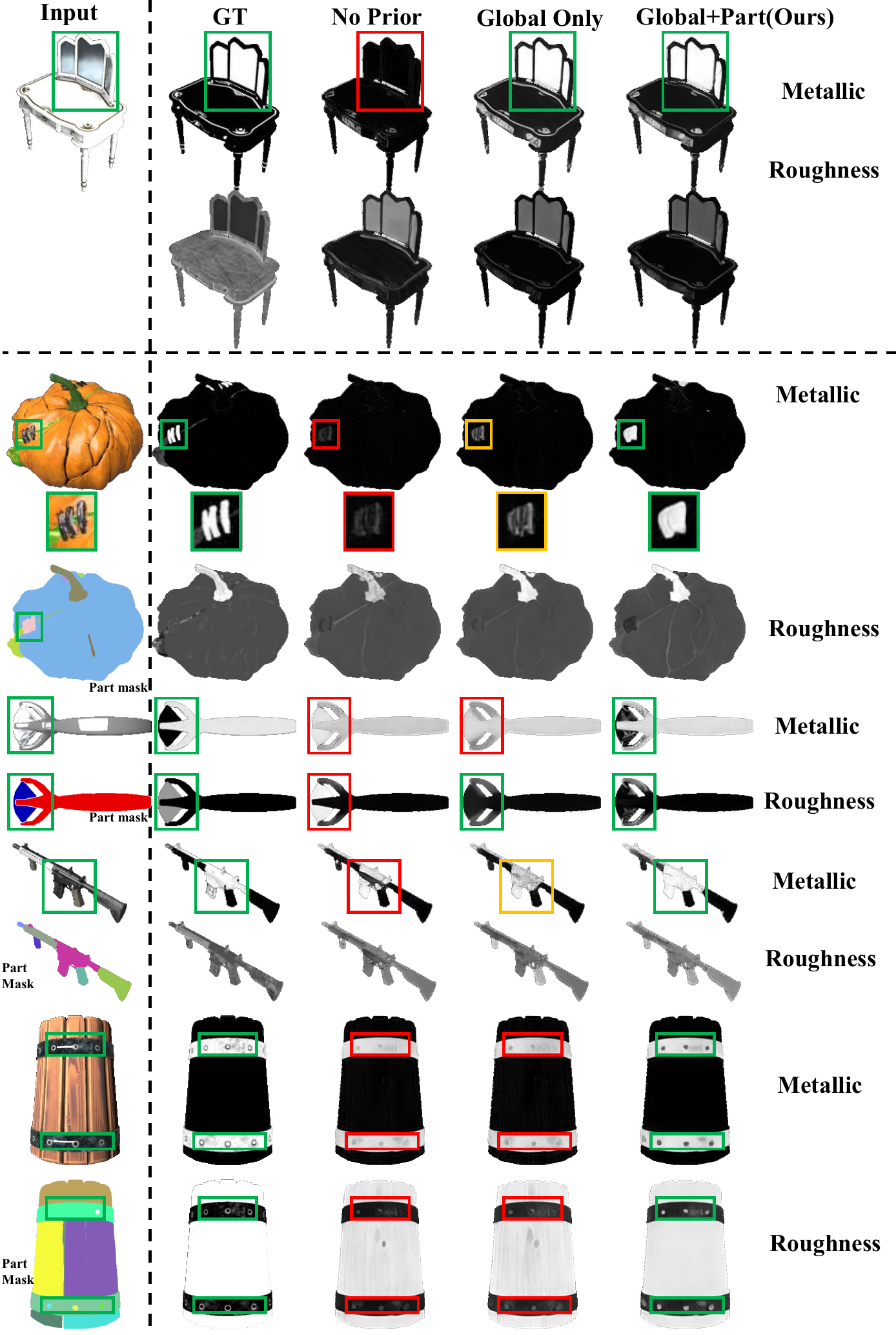}
    \caption{\textbf{Extended qualitative ablation study on the Objaverse dataset.} This figure demonstrates the complementary roles of global and part-wise features. For macroscopic objects like the vanity table (top row), global features alone are sufficient for material recovery. However, the pumpkin, the diamond ring, the rifle, and the metal screws on the wine glass illustrate that explicitly extracting part-wise priors (visualized as the mask map below the input) is crucial for robustly decoupling materials in localized, high-frequency regions.}
   \label{fig:ablation_appendix}
\end{figure*}

\begin{figure*}[htbp!]
  \centering
   \includegraphics[width=1.0\linewidth]{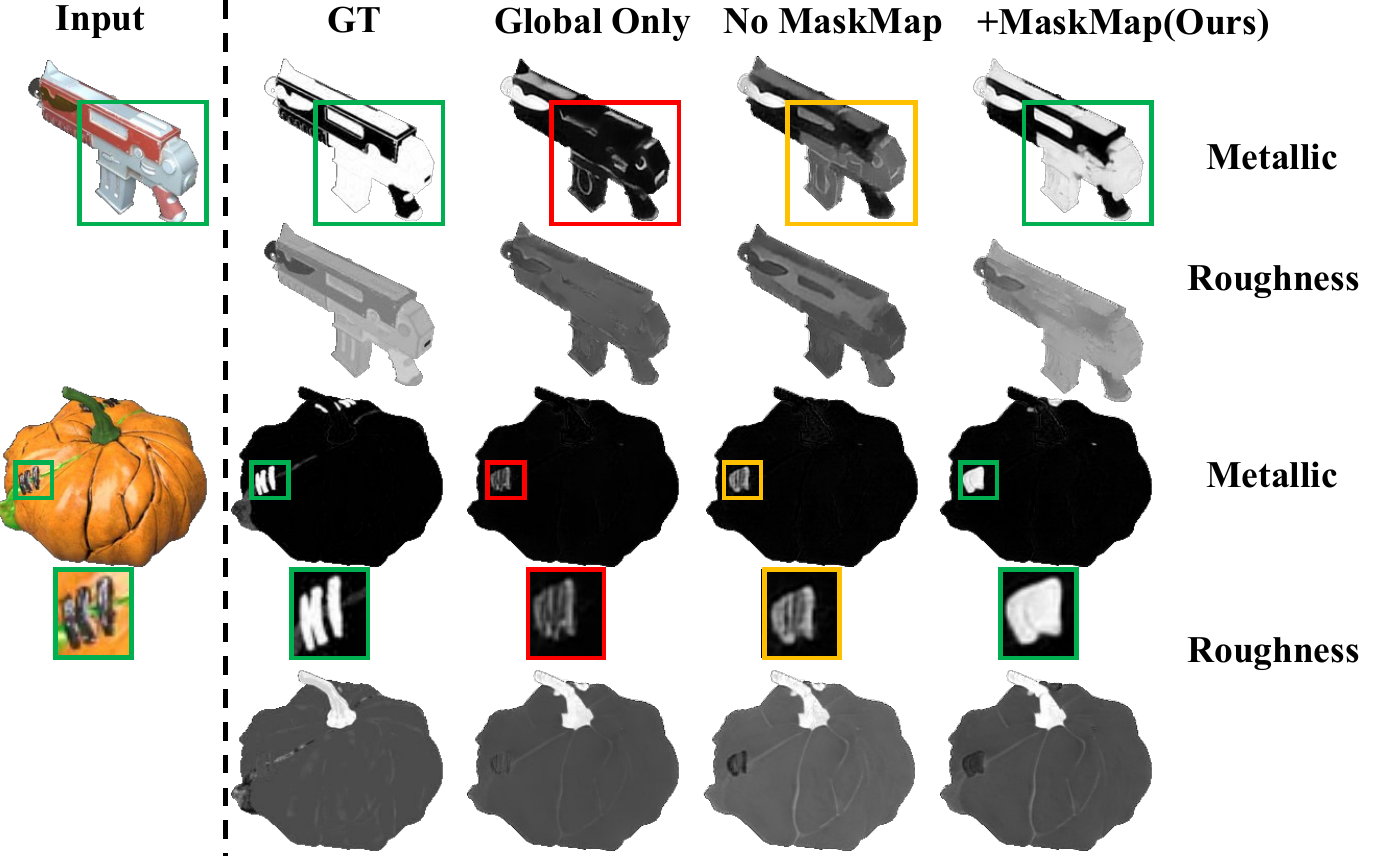}
   \caption{\textbf{Qualitative ablation on spatio-semantic decoupling.} ``Global Only'' misses localized materials like the metallic rifle receiver and the tiny pumpkin ring. ``No MaskMap'' provides correct but weak semantic cues for larger regions, yet may fail on micro-structures. By injecting the mask map as a spatial scaffold, our full model creates a strong spatio-semantic synergy, successfully yielding sharp boundaries, intense material responses, and robust recovery of fine-grained details.}
   \label{fig:ablation_maskmap}
\end{figure*}

\begin{figure*}[htbp!]
  \centering
   \includegraphics[width=1\linewidth]{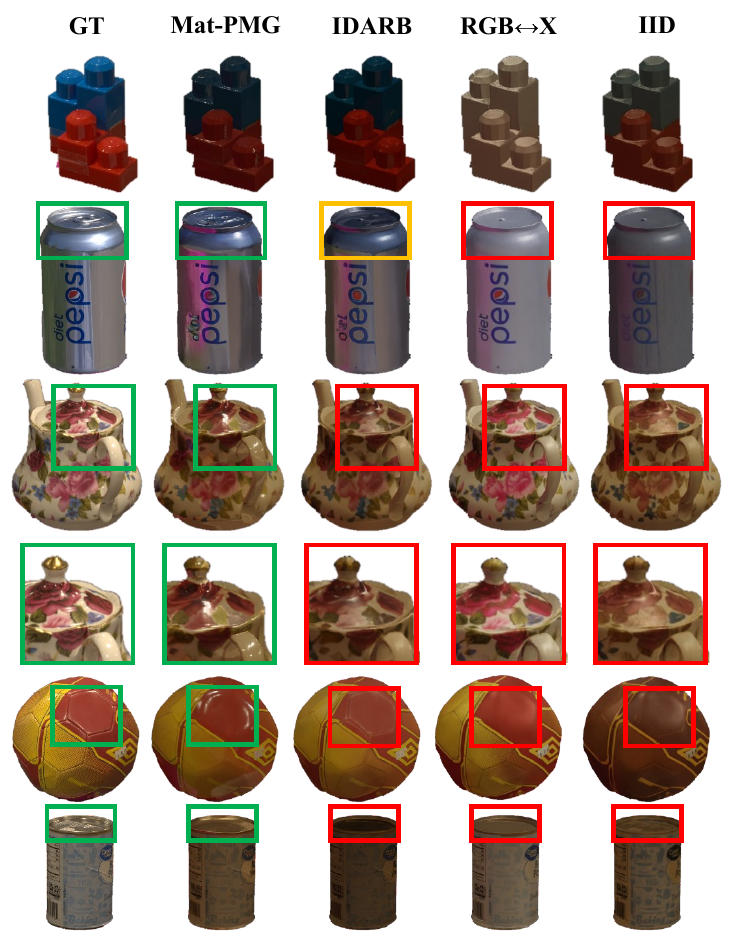}
\caption{\textbf{Qualitative relighting comparisons on Stanford-ORB~\cite{10.1145/3528223.3530177}.} Zoomed crops highlight our favorable relighting fidelity. Our method effectively resolves complex specularities and material ambiguities, such as the metallic reflections on the metallic cans and the glossy ceramic teapot, as well as the glossy plastic block and the glossy ball, whereas baselines tend to produce overly smooth or incorrectly colored diffuse appearances.}
    \label{fig:orb_appendix}
\end{figure*}

\begin{figure*}[htbp!]
  \centering
   \includegraphics[width=0.95\linewidth]{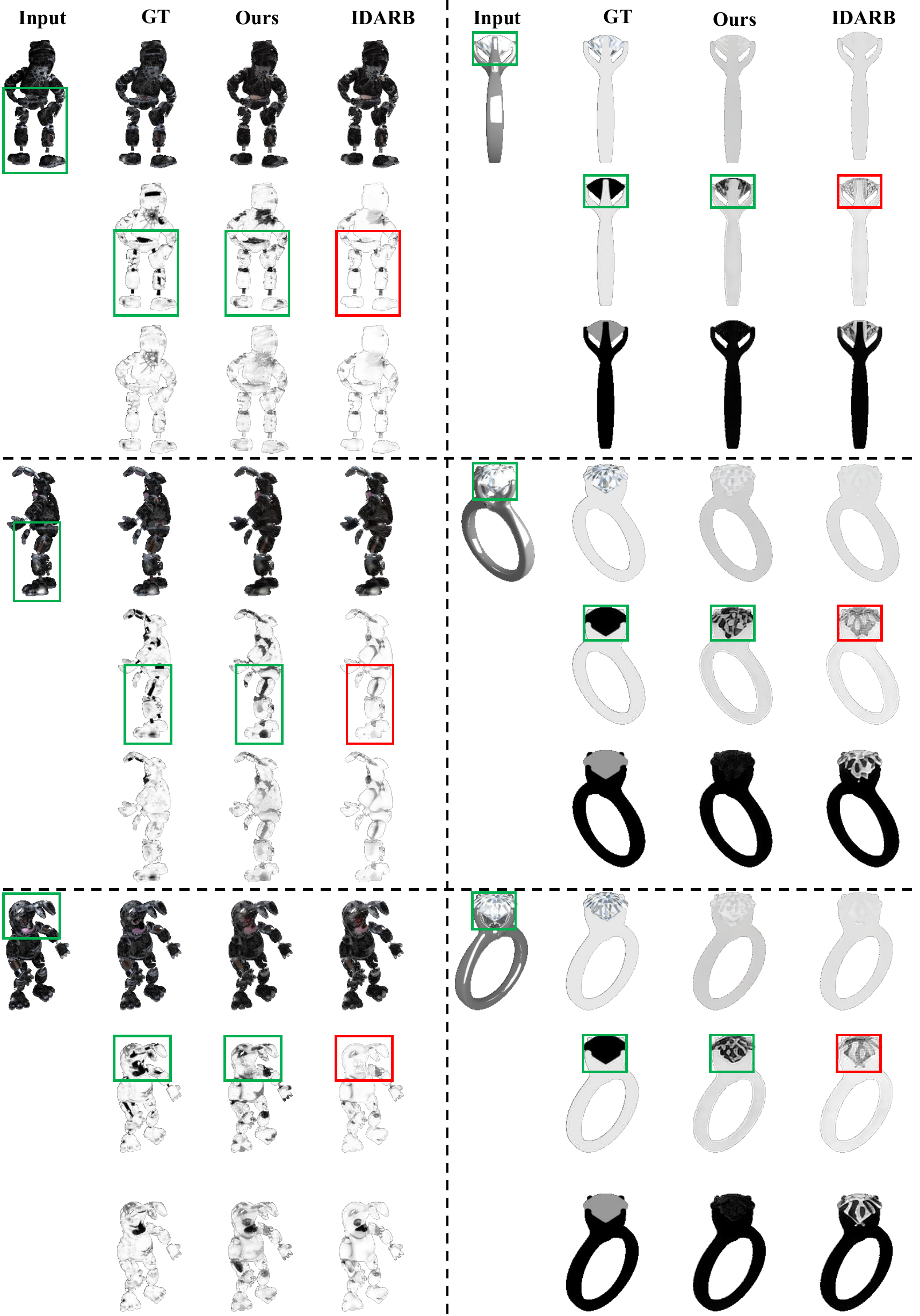}
    \caption{\textbf{Multi-view results on Objaverse.} Our method preserves the backbone's 3D consistency across three viewpoints while successfully mitigating material ambiguity. Unlike IDARB's severe material hallucinations, we successfully separate metallic/non-metallic parts (left robot) and correctly identify the non-metallic diamond (right) across all angles.}
   \label{fig:multi_view}
\end{figure*}

\begin{figure*}[htbp!]
  \centering
   \includegraphics[width=1.0\linewidth]{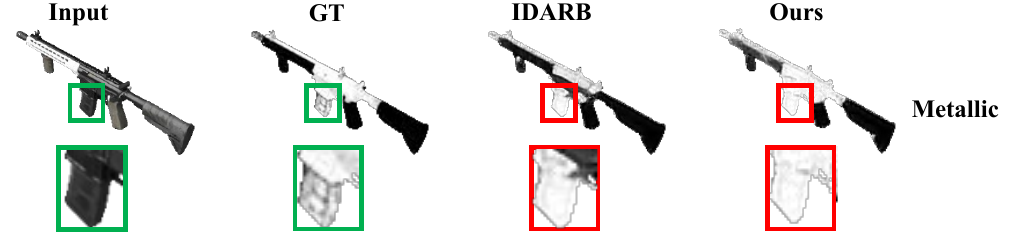}
   \caption{\textbf{Failure case on high-frequency material mixtures.} As discussed in the main text, highly intricate patterns (e.g., the alternating metal/non-metal textures on the rifle magazine in the red box) violate our part-wise low-frequency assumption. While our method successfully recovers small but spatially coherent material regions, it struggles with extremely dense, pixel-level alternating patterns (e.g., the specific highly-textured magazine).
   As a result, both the baseline and our method fail to capture the dense micro-variations, over-predicting the region as a uniform metallic surface.}
   \label{fig:limitation}
\end{figure*}

\begin{figure*}[htbp!]
  \centering
   \includegraphics[width=0.95\linewidth]{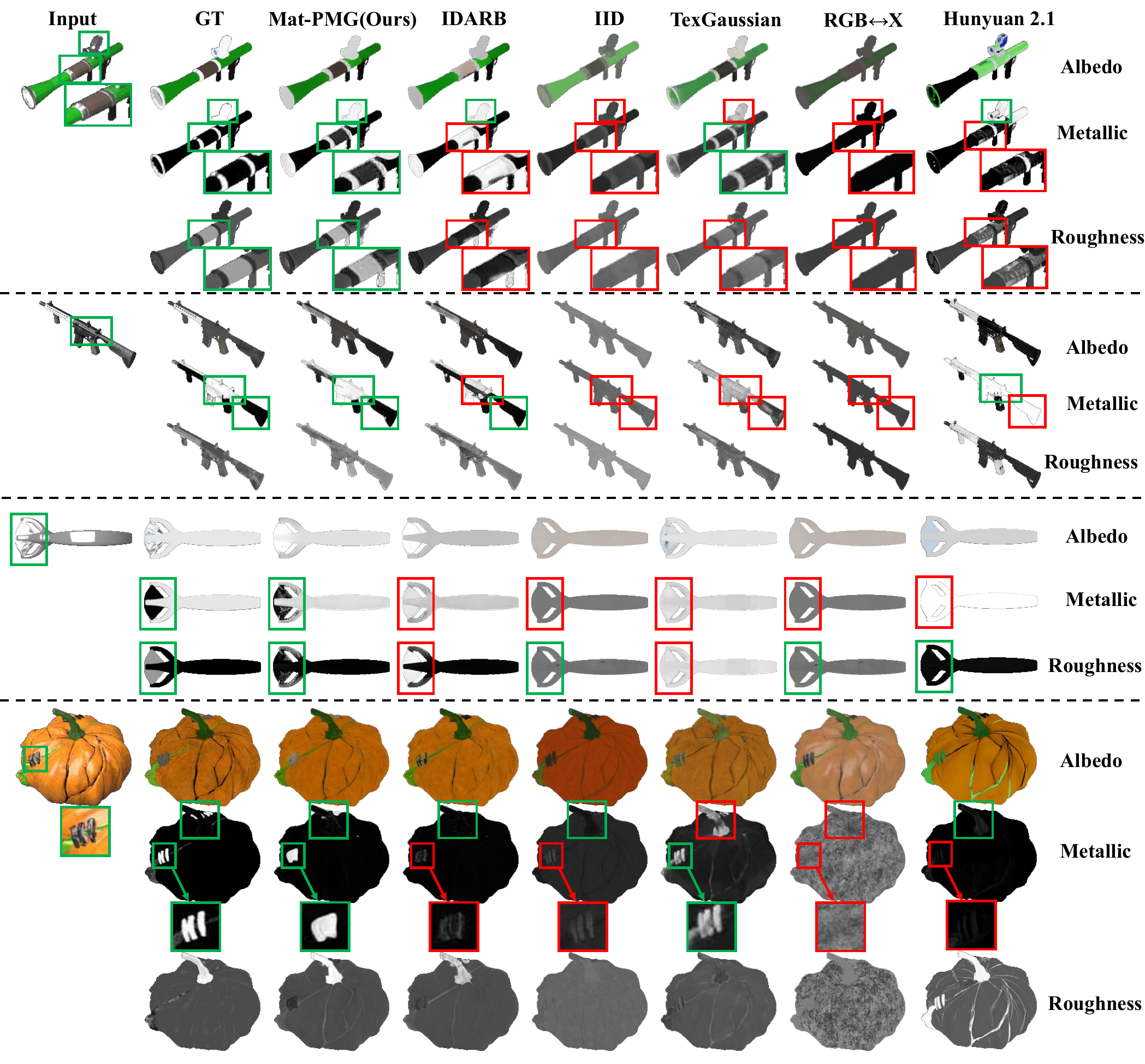}
    \caption{\textbf{Extended qualitative comparisons on the Objaverse dataset (Part I).} Our approach achieves highly competitive performance against evaluated baselines in predicting more accurate MR predictions. By effectively mitigating material ambiguity, we robustly recover complex textures (e.g., the coarse alternating metal/non-metal parts on the rifle) and tiny structures (e.g., the pumpkin ring) that are largely missed or severely hallucinated by baseline methods.}
   \label{fig:objaverse_1}
\end{figure*}

\begin{figure*}[htbp!]
  \centering
   \includegraphics[width=0.8\linewidth]{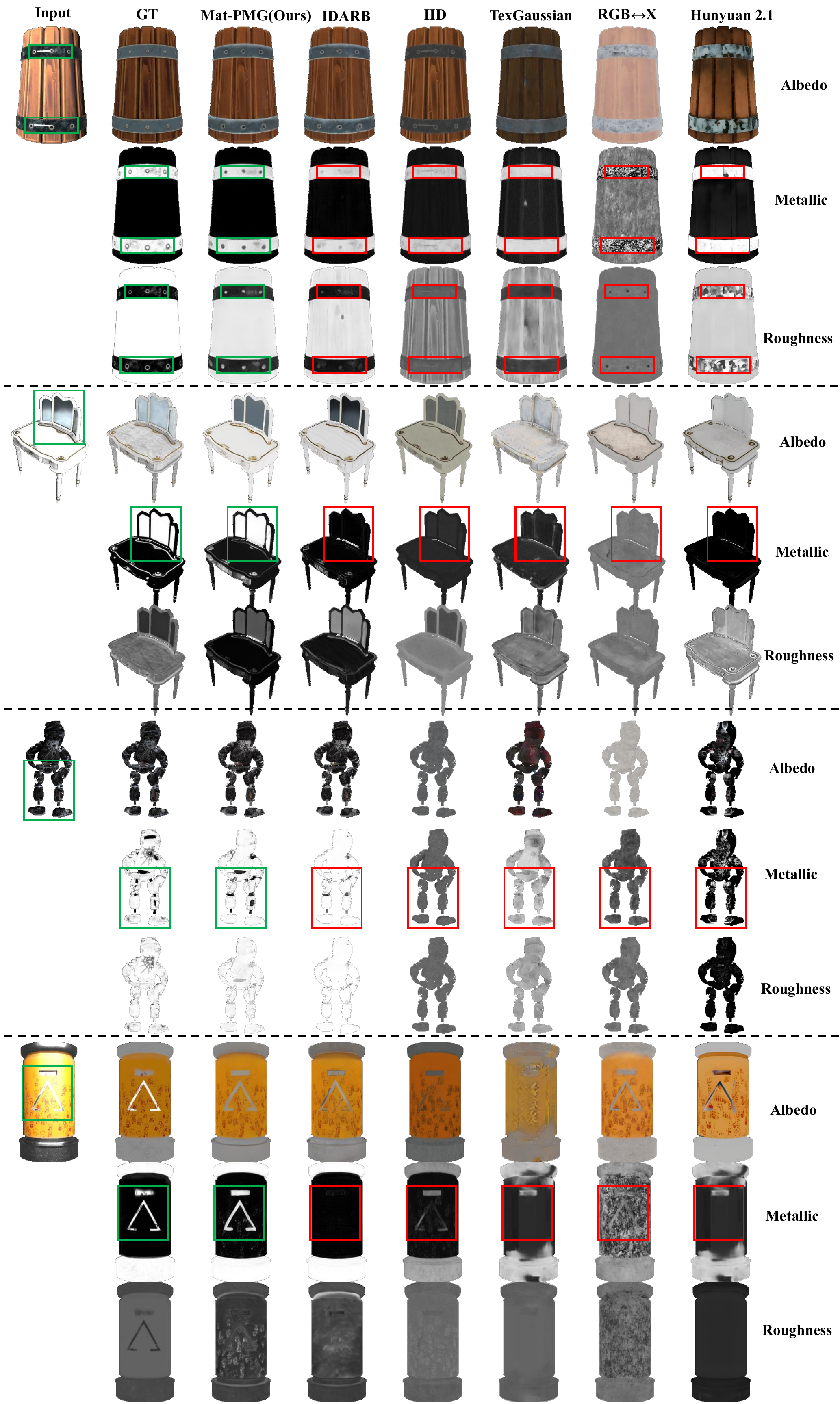}
    \caption{\textbf{Extended Objaverse comparisons (Part II).} Strong semantic priors rectify highlight-induced material errors (e.g., vanity table, robot), while explicit part-wise constraints robustly recover easily overlooked micro-structures (e.g., the barrel's metallic rivets).}
   \label{fig:objaverse_2}
\end{figure*}

\begin{figure*}[htbp!]
  \centering
   \includegraphics[width=1\linewidth]{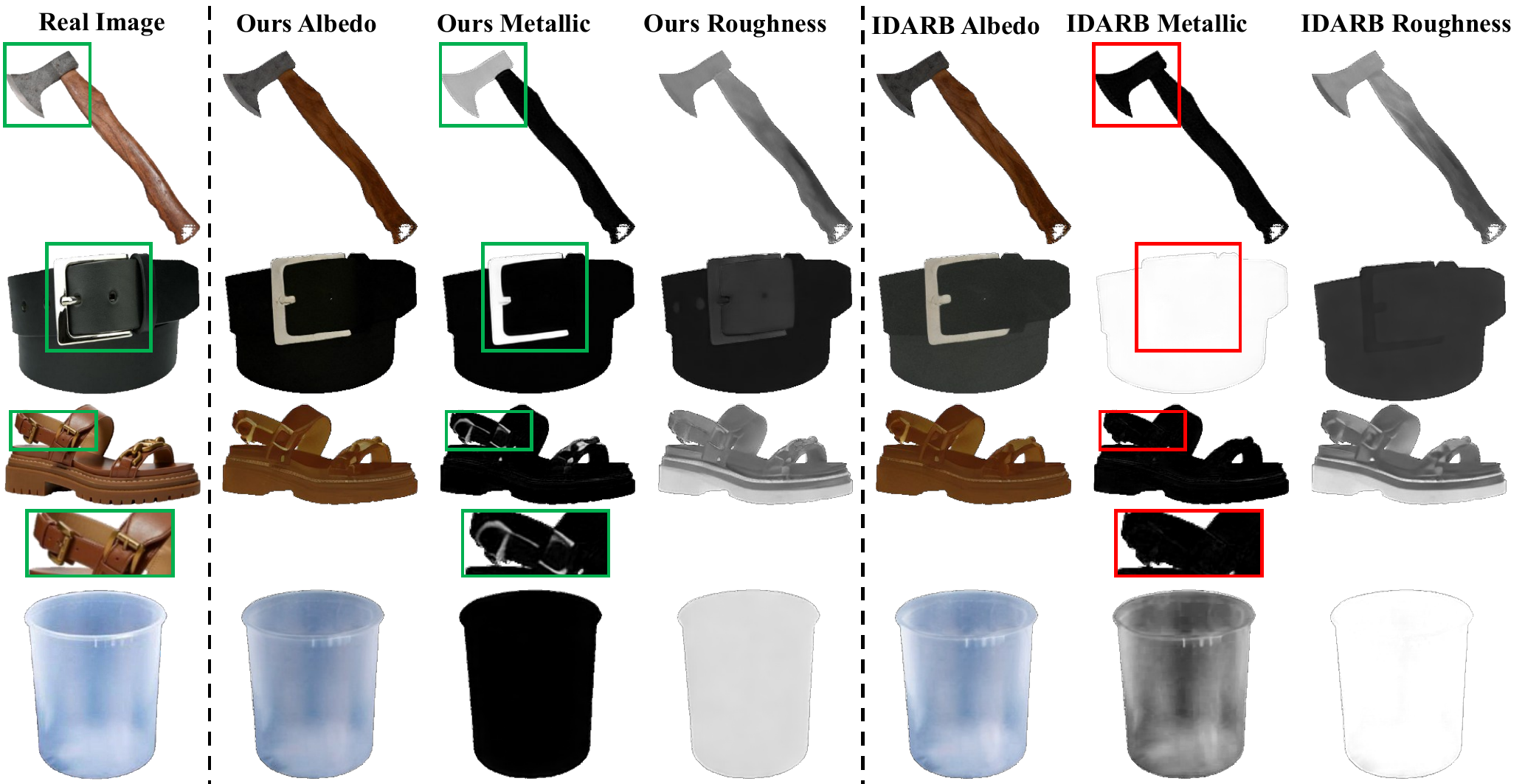}
    \caption{\textbf{Additional zero-shot qualitative results on real-world data.} Our approach exhibits strong generalization in unconstrained scenarios, effectively decoupling materials under severe lighting interference (e.g., the leather belt, axe, and plastic cup). It also demonstrates extreme precision in localizing fine-grained metallic parts, such as the sandal buckle (Row 3), which the baseline largely fails to recognize.}
   \label{fig:real_appendix}
\end{figure*}

\section{Network Architecture and Experimental Details}
\subsection{Data Processing}
For the Objaverse~\cite{Deitke_2023_CVPR} dataset, we adopt the training/test split from TexGaussian~\cite{Xiong_2025_CVPR}, utilizing 29k objects for training and 132 objects for testing. Notably, we discard objects from the original TexGaussian test set that overlap with the IDARB~\cite{li2025idarb} training set to minimize data leakage. For each Objaverse object, we use Blender to render 10 images from fixed viewpoints at $256 \times 256$ resolution, paired with their corresponding part masks and ground truth albedo, metallic, and roughness maps. These renderings are generated under random environment lighting.

Our real-world test images are collected from the internet. We apply SAM~\cite{kirillov2023segment} to remove the background, facilitating object-centric PBR estimation.

\subsection{Part-aware Priors and Adapters}
\subsubsection{Global and Part-wise Text Description}
For text annotation, we employ the Seed 1.6-VL MLLM to generate descriptions. For the global text description $T_{img}$, we input the entire object image and prompt the model to describe its overall visual features. For the part-wise text description $\{ T_{k} \}_{k=1}^{K}$ (illustrated in Fig.~\ref{fig:prompt}), we concatenate the full image (annotated with a red bounding box and a cyan mask to localize the target part) with the cropped part image as the input. We prompt the MLLM to describe the part's visual features and output a structured response, which includes: its material class, color, a categorical estimation of its metallic and roughness properties, and the MLLM's confidence score for this prediction. Low-confidence part texts are subsequently discarded. Note that the part-wise text generation relies on cloud-based MLLM services. Since its latency is bottlenecked by server queuing rather than local computation, we formulate it as a standard offline dataset preparation step.

\subsubsection{Global Image Features and Adapter}
For global image features $F_{img}$, we utilize the pre-trained DINOv2-base~\cite{oquab2023dinov2} model for feature extraction, yielding a feature map of size $768 \times 32 \times 32$. We then employ a Resampler $\mathcal{R}_{dino}^{(l)}$ to align its dimensionality with the text conditions. Specifically, $\mathcal{R}_{dino}^{(l)}$ contains 77 learnable queries (each with a dimension of 1024) and processes the image features to produce a $77 \times 1024$ feature vector. This compressed vector is subsequently injected into the U-Net's hidden state $H^{v(l)}$ via cross-attention. All the cross attention adapters are placed parallel to IDARB's cross attention block. 

\subsubsection{Colored Mask Map and Adapter}
The colored mask map $P_{mask}$ is processed by a 4-level Feature Pyramid Network (FPN)~\cite{lin2017feature}, denoted as $\mathcal{F}_{mask}$, to extract multi-scale features at $32 \times 32$, $16 \times 16$, $8 \times 8$, and $4 \times 4$ resolutions. Note that $\mathcal{F}_{mask}$ shares its weight across all blocks of the U-Net. To inject these spatial features, at each corresponding scale $l$, the feature map is passed through a zero-initialized $1 \times 1$ convolutional adapter, $\mathcal{I}^{(l)}_{mask}$, and added residually to the U-Net's hidden state $H^{(l)}$. 

\subsubsection{Our Masked Cross Attention}
To facilitate efficient masked cross-attention, we employ a ''gather-and-scale" strategy. We first apply an argmax operation along the mask channel to assign each pixel to a primary semantic part. By gathering the corresponding text Keys and Values based on these assignments, we construct dense feature sequences suitable for standard memory-efficient attention backends (e.g., xFormers). The attention outputs are subsequently scaled by the extracted mask weights to better preserve spatial continuity. This spatial reorganization generally reduces memory overhead while supporting multi-part feature routing.

\subsubsection{Training Details}
Following IDARB, we adopt a mixed training strategy that randomly alternates between the single-view and multi-view (using 3 views) modes. During testing, we evaluate the model's performance under both single-view and multi-view (using 4 views) settings.

We fine-tune the IDARB~\cite{li2025idarb} U-Net backbone using the zero terminal SNR schedule~\cite{Lin_2024_WACV} with v-prediction. We use an AdamW optimizer with a base learning rate of $2 \times 10^{-5}$. The entire training process takes 5 days on two A800 GPUs, with a batch size of 8 per GPU (resulting in a total batch size of 16). Our training is conducted on Ubuntu 22.04.5 using PyTorch 2.2.1 and CUDA 11.8. 

We adopt a progressive training strategy, incrementally introducing the multimodal priors:
\begin{enumerate}
\item First, we inject only the global text description $T_{img}$ and train the global text adapter $Attn_{text}^{(l)}$ for 10k steps.
\item Next, we add the global image features $F_{img}$, jointly training the cross-attention resampler $\mathcal{R}_{dino}^{(l)}$ and the global image adapter $Attn_{dino}^{(l)}$ for another 10k steps.
\item Finally, we introduce the part-wise text descriptions $\{ T_{k} \}_{k=1}^{K}$ and the colored mask map $P_{mask}$. For the remaining 8k steps, we jointly train these newly added components (i.e., the part-wise text adapter $Attn_{part}^{(l)}$, the mask prior encoder $\mathcal{F}_{mask}$, and the mask adapter $\mathcal{I}^{(l)}_{mask}$) alongside the previously introduced global modules and the U-Net backbone to achieve effective spatio-semantic synergy.
\end{enumerate}
Due to the complexity of data preprocessing and training pipelines, the complete code for data processing, training, and inference will be released upon publication.

\subsection{Baseline Details}

For a fair comparison, we fine-tune both the IID~\cite{Kocsis_2024_CVPR} and IDARB baselines on our specific dataset split. We fine-tune IDARB for 21k steps on two A800 GPUs, with a batch size of 12 per GPU. For IID, we fine-tune it for 9 epochs(enough for convergence). Since no training code is provided for RGB$\leftrightarrow$X~\cite{Zeng_2024}, we directly use their officially released checkpoints.

For the two 3D generation methods, TexGaussian~\cite{Xiong_2025_CVPR} and Hunyuan3D 2.1~\cite{hunyuan3d2025hunyuan3d}, we also utilize their official checkpoints. For each test subject, we provide the ground truth mesh and the required condition—a text prompt for TexGaussian or a single lit image for Hunyuan3D 2.1—strictly adhering to their official inference settings. We then use these methods to generate full 3D PBR materials, which are subsequently rendered back to the input viewpoint for 2D evaluation.

\begin{table*}

  \centering
  \begin{tabular}{c|cccc}
    \toprule
    Method & Albedo SSIM$\uparrow$ & Albedo PSNR$\uparrow$ & Rough. MSE$\downarrow$ & Metal. MSE $\downarrow$\\
    \midrule
    No Prior(IDARB) & 0.930 & 31.09 & 0.053 & 0.088 \\
    Global Only & 0.930 & \textbf{31.13} & 0.049 & 0.076 \\
    Part Only & 0.929 & 30.88 & 0.052 & 0.086 \\
    Global+Part(Ours) & \textbf{0.931} & \textbf{31.13} & \textbf{0.048} & \textbf{0.072} \\
    \bottomrule
  \end{tabular}
      \caption{\textbf{Complete ablation study on Objaverse~\cite{Deitke_2023_CVPR}.}}
      \label{tab:ablation_main_supp}
\end{table*}

\begin{table*}[t]

  \centering
  \begin{tabular}{l|cccc}
    \toprule
    Method & Albedo SSIM$\uparrow$ & Albedo PSNR$\uparrow$ & Rough. MSE$\downarrow$ & Metal. MSE $\downarrow$\\
    \midrule
    Backbone (IDARB~\cite{li2025idarb})  & 0.930 & 31.09 & 0.053 & 0.088 \\
    + Global Text Only                   & 0.930 & 30.89 & 0.054 & 0.080 \\
    + Global DINO Only                   & 0.930 & 31.12 & 0.057 & 0.091 \\
    \textbf{+ Both (Ours)} & 0.930 & \textbf{31.13} & \textbf{0.049} & \textbf{0.076} \\
    \bottomrule
  \end{tabular}
    \caption{\textbf{Quantitative ablation on global context (Objaverse~\cite{Deitke_2023_CVPR}).} We ablate the individual modalities on the canonical single view (Text vs. DINO).}
  \label{tab:ablation_global}
\end{table*}

\begin{table*}[t]

  \centering
  \begin{tabular}{l|cccc}
    \toprule
    Method & Albedo SSIM$\uparrow$ & Albedo PSNR$\uparrow$ & Rough. MSE $\downarrow$ & Metal. MSE $\downarrow$\\
    \midrule
    Global Context Only                  & 0.930 & 31.13 & 0.049 & 0.076 \\
    + Part Text (w/o $P_{mask}$)         & 0.930 & \textbf{31.21} & 0.050 & 0.074 \\
    + Part Text \& $P_{mask}$ (Ours) & \textbf{0.931} & 31.13 & \textbf{0.048} & \textbf{0.072} \\
    \bottomrule
  \end{tabular}
    \caption{\textbf{Quantitative ablation on part-wise priors (Objaverse~\cite{Deitke_2023_CVPR}).} Evaluated on the canonical single view, this confirms that our spatio-semantic decoupling (injecting both $P_{mask}$ and part text) yields the highest physical material fidelity.}
  \label{tab:ablation_part}
\end{table*}

\begin{table*}[t]
  \centering

  \begin{tabular}{@{}l r r@{}} 
    \toprule
    \textbf{Module / Component} & \textbf{\# Params (M)} & \textbf{Inference Time (ms)} \\
    \midrule
    Baseline (IDARB) & 1106.5 & 5726.7 \\
    \midrule
    \textbf{Global Priors} & & \\
    \quad Global Text Attn & + 48.0 & + 12.9 \\
    \quad Global DINO Attn & + 241.4 & + 84.0 \\
    \addlinespace 
    \textbf{Part-wise Priors} & & \\
    \quad Part Text Attn & + 48.0 & + 1064.2 \\
    \quad Mask Map Injector & + 89.3 & + 27.6 \\
    \midrule
    \textbf{Total (Ours)} & 1533.3 & 6915.4 \\
    \midrule
    \textbf{Relative Overhead} & + 38.6\% & + 20.8\% \\
    \bottomrule
  \end{tabular}
  \caption{\textbf{Detailed complexity and overhead analysis.} We report the parameters (M) and generation time (ms) overhead relative to the IDARB baseline. Our method introduces a $+38.6\%$ parameter increase (mostly from parallelizable DINO attention) but maintains efficiency with only a $+20.8\%$ time overhead. The initial prior extraction is an offline preprocessing step excluded from this latency.}
  \label{tab:complexity}
\end{table*}

\begin{table*}[htbp!]
    \centering

    \begin{tabular}{l c c c c | c c c}
        \toprule
        \multirow{2}{*}{Method} & \multicolumn{4}{c|}{\bf Relighting (Final Output)} & \multicolumn{3}{c}{\bf Albedo (Intrinsic)} \\
        \cmidrule(lr){2-5} \cmidrule(lr){6-8}
         & PSNR-H $\uparrow$ & PSNR-L $\uparrow$ & LPIPS $\downarrow$ & SSIM $\uparrow$ & Alb. PSNR $\uparrow$ & Alb. LPIPS $\downarrow$  & Alb. SSIM $\uparrow$\\
        \midrule
        \multicolumn{8}{l}{\textit{Single-view Setting (Core)}} \\
    IID &25.94 &31.38 &0.033 &0.985 &35.19 & 0.046 & \textbf{0.985} \\
    RGB$\leftrightarrow$X &26.54 &31.98&0.032 &\textbf{0.987} &\textbf{36.84} &\textbf{0.039} &\textbf{0.985}\\
    IDARB(single) &\textbf{27.14} &31.98 &0.035 &0.979 &34.20 &0.043 &0.981\\
    Mat-PMG(single)&26.90&\textbf{32.25} &\textbf{0.031} &0.982 &34.49 & 0.043 &0.981\\
        \midrule
        \multicolumn{8}{l}{\textit{Multi-view Extension}} \\
    IDARB(multi) &\textbf{27.07} &31.76 &0.037 &0.977 &\textbf{34.29} &\textbf{0.043} &\textbf{0.981}\\
    Mat-PMG(multi)&27.04&\textbf{32.43} &\textbf{0.030} &\textbf{0.982} & 34.15 & 0.044 &0.980 \\
        \bottomrule
    \end{tabular}
    \caption{\textbf{Comprehensive relighting and intrinsic albedo evaluation on Stanford-ORB~\cite{10.1145/3528223.3530177} under proper cropping.} We report both the final end-to-end relighting metrics and the intermediate intrinsic albedo metrics. (Note that PSNR-H and PSNR-L denote the Peak Signal-to-Noise Ratio evaluated in the linear HDR physical light space and the gamma-corrected LDR sRGB visual space, respectively.) While some baselines exhibit higher albedo scores, our method maintains consistent albedo fidelity compared to our backbone IDARB~\cite{li2025idarb}. Our method improves PSNR-L and perceptual metrics while maintaining comparable PSNR-H through high-precision metallic-roughness disentanglement.}
    \label{tab:orb_supp}
\end{table*}

\begin{table*}[htbp!]

\centering
\begin{tabular}{lcccc} 
\toprule
Method&Albedo SSIM$\uparrow$ &Albedo PSNR$\uparrow$ &Rough. MSE$\downarrow$ &Metal. MSE$\downarrow$\\
\midrule
\multicolumn{5}{l}{\textbf{Single-view Setting (Core)}} \\
    IID &0.923 &28.51 &0.077 &0.151 \\
    RGB$\leftrightarrow$X &0.909 &27.66 &0.092 &0.199 \\
    TexGaussian$^\dagger$ &0.910 &28.78 &0.060 &0.170 \\
    Hunyuan3D 2.1$^\dagger$ & 0.888 & 27.78 & 0.099 & 0.135 \\
    IDARB(single) &0.930 &31.09 &0.053 &0.088 \\
    Mat-PMG(single)&\textbf{0.931}&\textbf{31.13} &\textbf{0.048} &\textbf{0.072} \\
\midrule
\multicolumn{5}{l}{\textbf{Multi-view Extension}} \\
    IDARB(multi) &\textbf{0.936} &\textbf{31.85} &0.033 &0.050 \\
    Mat-PMG(multi)&\textbf{0.936}&31.75 &\textbf{0.032} &\textbf{0.039} \\
\bottomrule
\end{tabular}
\caption{\textbf{Complete quantitative results on Objaverse~\cite{Deitke_2023_CVPR}.} $^\dagger$ denotes 3D generative baselines evaluated zero-shot under their official inference settings.}
\label{tab:objaverse_supp}
\end{table*}

\begin{table*}[htbp!]
    \centering

    \begin{tabular}{l c c c c} 
        \toprule
        \multirow{2}{*}{\bf Method} & \multicolumn{2}{c}{\bf Metallic} & \multicolumn{2}{c}{\bf Roughness} \\
        \cmidrule(lr){2-3} \cmidrule(lr){4-5} 
         & Mean $\downarrow$ & 95\% CI & Mean $\downarrow$ & 95\% CI \\
        \midrule
        IDARB~\cite{li2025idarb} & 0.0894 & $\pm$0.0020 & 0.0539 & $\pm$0.0018 \\
        Mat-PMG & \bf 0.0735 &  $\pm$0.0025 & \bf 0.0505 &  $\pm$0.0017 \\
        \bottomrule
    \end{tabular}
        \caption{\textbf{Multi-seed evaluation (12 random inference seeds) for MSE and 95\% Confidence Intervals.} Our method outperforms IDARB~\cite{li2025idarb} with tight variance, demonstrating robust performance across different seeds.}
    \label{tab:multi_seed}
\end{table*}

\begin{table*}[htbp!]
    \centering

    \begin{tabular}{l c c c c c c} 
        \toprule
        \multirow{2}{*}{\bf Method} & \multicolumn{3}{c}{\bf Metallic} & \multicolumn{3}{c}{\bf Roughness} \\
        \cmidrule(lr){2-4} \cmidrule(lr){5-7} 
         & Mean $\downarrow$ & Median $\downarrow$ & $Q_3$  $\downarrow$ & Mean $\downarrow$ & Median $\downarrow$ & $Q_3$ $\downarrow$  \\
        \midrule
        IDARB~\cite{li2025idarb} & 0.0930 & 0.0273 & 0.0934 & 0.0608 & 0.0323 & 0.0722 \\
        Mat-PMG & \bf 0.0767 & \bf 0.0193 & \bf 0.0725 & \bf 0.0558 & \bf 0.0313 & \bf 0.0667 \\
        \bottomrule
    \end{tabular}
        \caption{\textbf{Per-sample MSE statistics evaluated on a single representative inference seed.} $Q_3$ denotes $75^{\text{th}}$ percentile. Because material prediction errors are inherently right-skewed, we evaluate robust statistics alongside the mean. Our method reduces the median Metallic MSE by 29.3\% and consistently lowers the $Q_3$ bounds, successfully mitigating extreme long-tail failures compared to IDARB~\cite{li2025idarb}.}
    \label{tab:per_sample}
\end{table*}

\begin{figure*}[htbp!]
  \centering
   \includegraphics[width=1\linewidth]{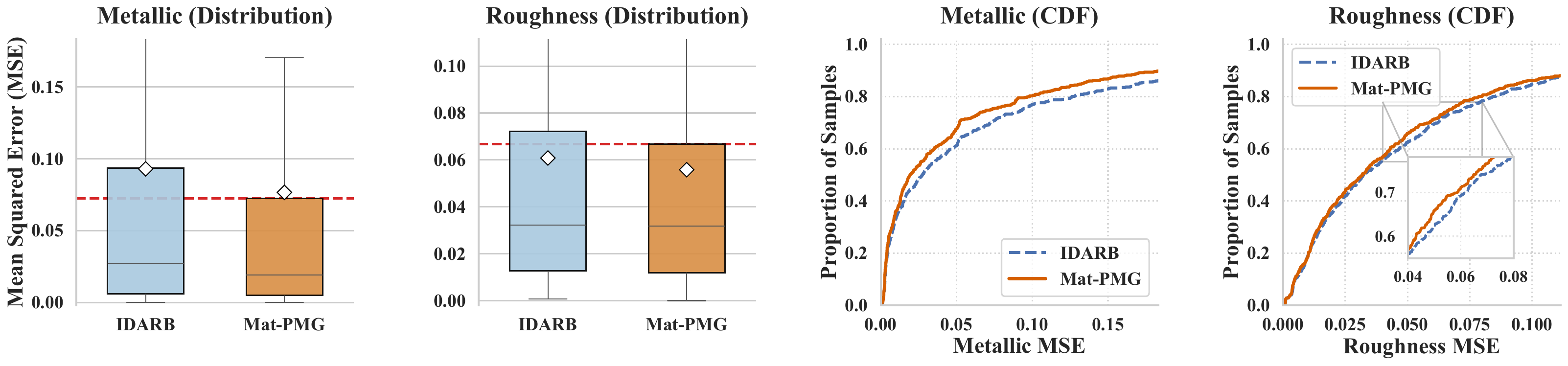}
\caption{\textbf{Comprehensive Per-sample Statistical Analysis of Material Prediction Errors.} \textbf{Left (Boxplots):} MSE distributions for Metallic and Roughness. White diamonds indicate mean values; red dashed lines represent the $75^{\text{th}}$ percentile of our Mat-PMG method. \textbf{Right (CDF Curves):} Cumulative Distribution Functions of the errors. Our method (orange) yields a higher proportion of success predictions compared to the baseline IDARB~\cite{li2025idarb} (blue) across almost all error thresholds. This highlights our performance advantage within typical error intervals.}
    
\label{fig:per_sample}
\end{figure*}

\section{Detailed Ablation Studies}
All ablation studies are conducted under the canonical single-view setting.

\subsection{Complete Ablation Study Results of the Main Text}
Tab.~\ref{tab:ablation_main_supp}, and Fig.~\ref{fig:ablation_appendix} present the complete quantitative and qualitative results of our ablation study. While the global prior rectifies macroscopic categorical errors (e.g., recognizing the rifle receiver as metal or recovering the vanity table), it fundamentally struggles with high-frequency local details. By explicitly injecting part-wise structural scaffolds, our full model successfully overcomes this limitation, robustly recovering micro-parts like the pumpkin ring and barrel rivets, and correctly identifying the non-metallic diamond.

\subsection{Ablation on Global Context} 
Tab.~\ref{tab:ablation_global} presents a detailed analysis of our global context design. Relying on either global text or global DINO features individually yields suboptimal performance. Notably, utilizing DINO features alone can even interfere with the training dynamics, leading to a degradation in metrics compared to the baseline. However, when combined, the two modalities exhibit strong synergy, significantly improving both Metallic and Roughness (MR) predictions. This establishes a robust macroscopic foundation for the subsequent injection of part-wise priors.

\subsection{Ablation on Part-wise Priors} 

Tab.~\ref{tab:ablation_part} and Fig.~\ref{fig:ablation_maskmap} provide the quantitative and qualitative ablations for our part-wise priors. ``+ Part Text (w/o $P_{mask}$)'' explicitly ablates the mask map injector, relying solely on masked cross-attention.

Introducing the explicit mask map ($P_{mask}$) strongly reinforces spatial constraints. This design not only ensures that fine-grained micro-parts are robustly localized but also creates a powerful spatio-semantic synergy with the subsequent masked cross-attention. By relieving the attention module from the burden of spatial localization, the network can allocate its full capacity toward refining the material quality, thereby yielding highly favorable and more accurate MR predictions.

\section{Complexity and Overhead Analysis}
Tab.~\ref{tab:complexity} details the parameter and generation time overhead of our method. Overall, we introduce a $38.6\%$ parameter increase and a modest $20.8\%$ time overhead over the baseline. Notably, the Global DINO Attention accounts for most of the new parameters ($+241.4$M) but adds minimal latency ($+84.0$ ms) due to its highly parallelizable nature. Conversely, the Part Text Attention introduces the primary time overhead ($+1064.2$ ms). This is a justified trade-off: processing dense, fine-grained text prompts across local regions is exactly what empowers our model to favorably recover complex micro-structures. Although these micro-structures occupy a small fraction of total pixels (yielding marginal gains in global quantitative metrics), correctly decoupling them is critical for the physical fidelity and perceptual quality of the final assets. Note that the initial extraction of part-wise priors is a one-time offline preprocessing step, excluded from this generation latency.

\section{Generalization to Real-World Benchmarks (Stanford-ORB)}

To further validate the generalization capabilities of our method, we conduct real-world relighting experiments on the Stanford-ORB dataset~\cite{10.1145/3528223.3530177}. All evaluated models, including our Mat-PMG and the PBR estimation baselines, are trained on the synthetic Objaverse dataset (same as the main text) and evaluated on Stanford-ORB under the provided illumination conditions without any fine-tuning. To ensure a fair and rigorous evaluation, we apply a standardized bounding-box cropping protocol to the input images prior to PBR prediction and metric computation. This normalization maximizes the effective resolution of the target object and eliminates metric inflation caused by uninformative background regions, ensuring that all baselines are evaluated under the exact same stringent criteria.

We explicitly clarify the positioning of these experiments: our primary objective is to demonstrate the effectiveness of our physical material (metallic-roughness) disentanglement on in-the-wild images, rather than to compete with state-of-the-art, optimization-based 3D relighting pipelines. Since our framework performs feed-forward PBR estimation without relying on geometric optimization or scene-specific tuning, our metrics should be interpreted as a measure of intrinsic material fidelity.

Quantitative results are detailed in Tab.~\ref{tab:orb_supp}. In the single-view setting, our Mat-PMG achieves highly competitive relighting results, reaching a PSNR-L of 32.25 and an LPIPS of 0.031, outperforming most baselines in perceptual quality. This trend consistently holds in the multi-view extension (PSNR-L: 32.43, LPIPS: 0.030, SSIM: 0.982). Because our method strictly focuses on Metallic-Roughness (MR) disentanglement, our intrinsic albedo prediction scores are comparable to our backbone IDARB~\cite{li2025idarb}, though slightly lower than methods like RGB$\leftrightarrow$X~\cite{Zeng_2024} (e.g., Albedo PSNR of 36.84). However, our method demonstrates superior final relighting fidelity. This confirms that our method successfully disentangles the MR components, yielding a more physically accurate relighting response.

Qualitative comparisons (Fig.~\ref{fig:orb_appendix}) strongly support this disentanglement capability. For instance, on the metallic Diet Pepsi can and the metallic top of the baking powder can, our method favorably recovers sharp metallic specularities, whereas baselines either exhibit overly dark or matte finishes due to misestimated metallicity. Furthermore, we successfully recover sharp specular highlights on complex glossy surfaces—such as the ceramic teapot, plastic building blocks, and the glossy ball—where baselines tend to yield flat, diffuse appearances. While minor color inaccuracies may occasionally persist in the albedo prediction (largely stemming from inherent color ambiguities in the Stable Diffusion prior), our method achieves significantly enhanced physical fidelity where it matters most: the material-dependent relighting response.

\section{Additional Experiment Results}
\subsection{Multi-view Results} 
The proposed method does not degrade the multi-view PBR predictive capabilities inherent to the IDARB backbone. As shown in Fig.~\ref{fig:multi_view}, the generated results maintain strong multi-view consistency across all viewpoints. Furthermore, consistent with our single-view findings on the Objaverse dataset, our approach successfully preserves its fundamental advantage of mitigating material ambiguity even under multi-view settings.

\subsection{Visualization of Limitations on High-Frequency Materials}
In the main text, we discussed the vulnerability of our piecewise low-frequency assumption when handling intricate, spatially varying materials. Fig.~\ref{fig:limitation} provides a visual example of this limitation. While our method successfully recovers spatially coherent material regions (e.g., the rifle receiver in Fig.~\ref{fig:objaverse_1}), it struggles with extremely dense, pixel-level alternating patterns (e.g., the specific highly-textured magazine in Fig.~\ref{fig:limitation}). Because our part-aware injection fundamentally constructs piecewise smooth spatial scaffolds, it cannot perfectly decouple these extreme pixel-level variations. Consequently, similar to the IDARB baseline, our method smooths out these micro-textures, yielding a predominantly homogeneous metallic prediction over the mixed region.

\subsection{Complete Results of the Main Text}
To further demonstrate the robustness and generalization of our approach, we provide complete quantitative and extended qualitative comparisons on both the Objaverse dataset (Tab.~\ref{tab:objaverse_supp}, Fig.~\ref{fig:objaverse_1}, Fig.~\ref{fig:objaverse_2}) and real-world in-the-wild images (Fig.~\ref{fig:real_appendix}). 

Consistent with the main text, Tab.~\ref{tab:objaverse_supp} shows that while our method effectively improves Metallic-Roughness (MR) estimation, it preserves the albedo prediction quality without degradation (performing on par with our IDARB backbone) and does not compromise the high-frequency generative capabilities of the SD prior.

The extended qualitative results highlight two core advantages of our method. First, by leveraging the rich semantic priors from foundation models, our approach effectively rectifies severe material ambiguities, even under challenging specular highlights or complex lighting conditions (e.g., the vanity table and robot in Fig.~\ref{fig:objaverse_2}, the leather belt and axe in Fig.~\ref{fig:real_appendix}). Second, explicit part-wise spatial constraints ensure the robust capture of easily overlooked micro-structures, such as the tiny rivets on the wooden barrel (Fig.~\ref{fig:objaverse_2}) and the metallic buckle on the sandal (Fig.~\ref{fig:real_appendix}).

\subsection{Robustness \& Per-Sample Analysis}
We use seed 42 in all the training processes and all the results of the main paper. To further validate the effectiveness of our proposed method and rule out the interference of the inherent stochasticity in Stable Diffusion, we conduct comprehensive multi-seed and per-sample statistical analyses.

First, our multi-seed evaluation on Objaverse~\cite{Deitke_2023_CVPR} across 12 random inference seeds confirms highly consistent performance (Tab.~\ref{tab:multi_seed}). By achieving tight 95\% Confidence Intervals (CIs), we demonstrate that our method's advantage over the baseline is robust against variations in random seeds. This explicitly confirms that our performance gains stem from the architectural design of our decoupled multimodal guidance rather than cherry-picked random seeds.

Furthermore, our comprehensive per-sample analysis evaluated on a single representative inference seed (Tab.~\ref{tab:per_sample} and Fig.~\ref{fig:per_sample}) highlights our advantage in suppressing error variance.  Because material prediction errors are inherently right-skewed, we evaluate robust statistics alongside the mean. By explicitly introducing part-aware physical priors, our part-aware constraints successfully reduce the median Metallic MSE by 29.3\% and consistently lower the $75^{\text{th}}$ percentile ($Q_3$) bounds, effectively mitigating severe long-tail failures. This advantage is corroborated by our Cumulative Distribution Function (CDF) curves, which show that our method generally yields a higher proportion of accurate predictions over most practical error thresholds. 

Ultimately, while micro-structures occupy few pixels (yielding marginal global mean gains), correctly decoupling them is critical for physical fidelity. Our part-aware prior achieves authentic recovery exactly where baselines suffer from extreme failure cases.

\end{document}